\documentclass[letterpaper]{article} 
\usepackage{aaai2027}  
\usepackage[hyphens]{url}  
\usepackage{graphicx} 
\usepackage{natbib}  
\usepackage{caption} 
\usepackage{algorithm}
\usepackage{algorithmic}
\DeclareCaptionStyle{ruled}{labelfont=normalfont,labelsep=colon,strut=off} 

\usepackage{booktabs}

\usepackage{amsmath}
\usepackage{amssymb}
\usepackage{amsthm}
\newtheorem{theorem}{Theorem}
\newtheorem{proposition}{Proposition}
\newtheorem{lemma}{Lemma}

\theoremstyle{remark}

\newcommand{\family}{\mathcal{U}}
\newcommand{\predprob}{\widehat P}
\newcommand{\score}{S}
\newcommand{\qhat}{\widehat q}
\newcommand{\Chat}{\widehat C}
\newcommand{\Dtrain}{D_{\mathrm{train}}}
\newcommand{\Dtune}{D_{\mathrm{tune}}}
\newcommand{\Dcal}{D_{\mathrm{cal}}}
\newcommand{\Dtest}{D_{\mathrm{test}}}

\title{Beyond Unimodality: Length-Minimizing Ordinal Conformal Prediction Sets with Controlled Fragmentation}
\author{
    Zijian Zhang\equalcontrib\textsuperscript{\rm 1},
    Zichuo Wang\equalcontrib\textsuperscript{\rm 1},
    Yuanjie Shi\textsuperscript{\rm 1},
    Yan Yan\thanks{Corresponding author}\textsuperscript{\rm 1}
}
\affiliations{
    \textsuperscript{\rm 1}School of Electrical Engineering and Computer Science, Washington State University\\

    \{zijian.zhang2, zichuo.wang, yuanjie.shi, yan.yan1\}@wsu.edu
}

\begin{document}

\maketitle

%
%
%
\begin{abstract}
Conformal prediction (CP) provides finite-sample marginal coverage for ordinal classification,
but existing methods return either a single interval or an unrestricted subset that may be highly fragmented.
These two extremes create a practical trade-off: a single interval may span low-probability valleys under multimodal uncertainty, whereas a fragmented subset may be difficult to interpret and use in downstream decisions.
To flexibly control how fragmented prediction sets can be, we augment the common coverage-efficiency objective with a hard per-sample budget of at most $M$ contiguous intervals.
The formulation recovers the single-interval family of ordinal CP at $M{=}1$ and the unrestricted family when the interval budget is removed ($M{=}\infty$).
We instantiate the few-interval case of the framework with a new algorithm, length-minimizing
ordinal conformal prediction sets (LMO-CPS),
which finds, for each input and probability-mass target, the shortest region satisfying this budget.
Since these pointwise-optimal regions need not be nested across mass levels, they cannot be calibrated directly as a conformal family.
We therefore score each label by the smallest mass at which it enters an optimal region, producing the nested family required for split-CP calibration.
Filling the shortest gaps then enforces the budget without reducing coverage.
We prove exact per-sample length optimality of candidate regions before calibration, finite-sample marginal coverage for the final sets under exchangeability and minimality of gap filling.
Across six benchmarks, held-out selection uses multiple intervals on the three datasets with substantial multimodality, reducing set size by $6.7\%$-$25.2\%$ relative to minimum-length conformal prediction sets (min-CPS) at comparable coverage, and returns to one interval in most trials elsewhere.
Compared with unrestricted ordinal prediction sets (OPS), LMO-CPS remains close in set size while enforcing the interval budget.
\end{abstract}

\begin{links}
\link{Code}{https://github.com/xrty/LMO-CPS}
\end{links}

\section{Introduction}
\label{sec:intro}

Ordinal classification predicts a discrete label from a naturally ordered
set, and it supports decisions in disease-severity grading, credit-risk
assessment and age estimation
\citep{niu2016ordinal,fernandez2013addressing,albuquerque2021ordinal}.
Conformal prediction (CP) turns a trained model into a set of plausible labels
with finite-sample marginal coverage under exchangeability
\citep{vovk2005algorithmic,shafer2008tutorial,angelopoulos2023gentle}.
Such sets can aid human decisions, but their utility depends on presenting a
small and usable collection of alternatives. Human-subject studies report
benefits from conformal sets and also find that larger sets can increase
cognitive load and reduce usefulness
\citep{babbar2022utility,cresswell2024human,zhang2024utility}.
For ordinal outputs, usability therefore depends on the shape of the set as
well as its cardinality.

\begin{figure}[t]
\centering
\includegraphics[width=0.47\textwidth]{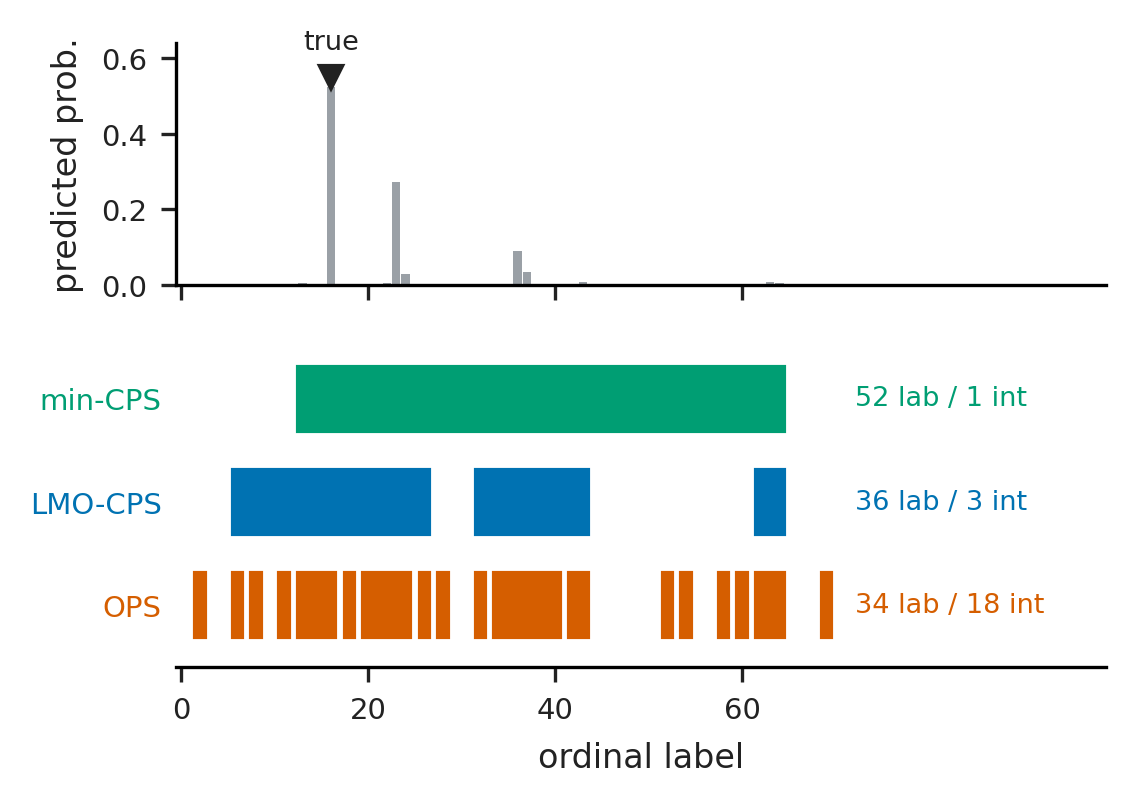}
\caption{Three ordinal CP methods on one held-out DEW input, at
$\alpha{=}0.1$ using the same calibration split. The predictive distribution has
three separated probability peaks with empty valleys between them. \textbf{min-CPS}
(green), constrained to a single mode-anchored interval, spans every valley
and returns $52$ labels in $1$ interval. \textbf{LMO-CPS} (blue), at its
$\Dtune$-selected budget $M^{\star}{=}3$, skips two gaps and returns
$36$ labels in $3$ intervals.
\textbf{OPS} (orange), which has no interval budget, returns a comparable
$34$ labels but shatters them into $18$ disjoint pieces. 
All three sets cover
the true label (marker). 
LMO-CPS is the only method that is both compact and interval-bounded.}
\label{fig:motivation}
\end{figure}

Recent structured CP work studies unions of a fixed number of intervals for
real-valued responses \citep{gao2025volume}, showing that component count is a
meaningful set-family constraint. Existing ordinal methods, however, mainly
instantiate two endpoints. Ordinal adaptive prediction sets (Ordinal APS)
\citep{lu2022ordinal}, Conformal Predictions for Ordinal Classification
(COPOC) \citep{dey2023copoc}, and minimum-length conformal prediction sets
(min-CPS) \citep{mincps2026} return one contiguous interval. At the other
endpoint, distribution-free ordinal prediction sets (OPS)
\citep{chakraborty2024ops} may return any subset of the label line. None of
these ordinal methods exposes a user-chosen finite budget between one interval
and an unrestricted set.

The endpoints fail in different ways. A single interval must include every
label between separated peaks. In the held-out DEW example in
Figure~\ref{fig:motivation}, min-CPS spans the valleys and returns $52$ labels
in one interval. LMO-CPS uses three intervals to skip two gaps and
returns $36$ labels. OPS returns a similarly compact set of $34$ labels, but
fragments it into $18$ pieces. This behavior also appears across inputs. On
UTKFace, marginal OPS averages $7.22$ intervals per output for about a $5\%$
reduction in set size relative to LMO-CPS, while on IMDB-WIKI it is nearly
contiguous. Cardinality alone therefore does not specify the output interface.

We connect the endpoints through an \emph{interval-budgeted} family. For a
user-specified $M$, the target predictor minimizes expected set size subject
to marginal coverage and at most $M$ contiguous intervals per input. The
family recovers the single-interval class at $M{=}1$ and the unrestricted
class as the budget is removed. We instantiate it with \emph{length-minimizing
ordinal conformal prediction sets} (LMO-CPS). Given predicted class
probabilities over $K$ ordered labels and a target predicted probability $\tau$,
LMO-CPS finds the shortest union of at most $M$ intervals whose predicted probability
reaches $\tau$. Here $\tau$ indexes the family before calibration. Split CP
later calibrates the minimum inclusion level and thereby selects the operating
level from this family. A length-indexed dynamic program computes the maximum predicted probability for
every possible length limit in $O(K^2M)$ time. These values recover an exact
pointwise optimum for every target $\tau$.

The pointwise optima need not be nested as $\tau$ changes, so they cannot be
calibrated directly as a conformal family. LMO-CPS records the minimum inclusion level of each label, calibrates
the resulting scalar score by split CP, and fills the shortest gaps only when the calibrated set
exceeds $M$ intervals. These steps provide exact pointwise optimization,
finite-sample marginal coverage, and a budgeted deployed output with the
minimum added cardinality. The pointwise length theorem applies to each predicted probability
optimal region, not to the final projected set.

Across six benchmarks, held-out selection uses multiple intervals on the
three datasets with substantial multimodality and reduces set size by
$6.7\%$-$25.2\%$ relative to min-CPS at comparable coverage. Against the best of Naive CDF, Ordinal APS, and weighted conformal risk control (WCRC) on each dataset,
the average reduction is $15.2\%$, with a maximum
of $55.0\%$. LMO-CPS remains close to unrestricted OPS in size while bounding
its interval count on every input.

\noindent\textbf{Contributions are summarized as follows.}
\begin{itemize}\itemsep1pt \parskip0pt \parsep0pt
\item We formulate ordinal CP with a hard per-input budget of at most $M$
contiguous intervals, connecting the one-interval and unrestricted ordinal
families through an explicit deployment contract.
\item We develop an exact $O(K^2M)$ dynamic program for all length limits, a minimum inclusion level
for standard split-CP calibration, and a shortest-gap projection. We prove
pointwise length optimality of its selected regions, marginal coverage for the calibrated
and deployed sets, and minimum added cardinality for the projection.
\item On six benchmarks, LMO-CPS improves predictive efficiency where
multimodality makes additional intervals useful, returns to one interval in
most other trials, and controls fragmentation that unrestricted OPS leaves
input-dependent.
\end{itemize}

\section{Related Work}
\label{sec:related}

\paragraph{Ordinal classification and conformal prediction.}
Ordinal classification predicts naturally ordered labels
\citep{WangSurvey2025,gutierrez2015ordinal,pedregosa2017consistency} and is
used in age estimation, aesthetics assessment, retinal grading, clinical risk
stratification and credit rating
\citep{niu2016ordinal,wang2023ord2seq,he2022rethinking,yu2024clip,cheng2023robust,albuquerque2021ordinal,zhang2024new,kwon1997ordinal,fernandez2013addressing}.
Conformal prediction provides finite-sample marginal coverage under
exchangeability
\citep{vovk1999machine,vovk2005algorithmic,shafer2008tutorial,angelopoulos2023gentle},
with split variants using a held-out quantile
\citep{papadopoulos2002inductive,lei2018distribution,oliveira2024split}.
Prior work improves efficiency through score design, regularization and label
ranks
\citep{romano2020classification,angelopoulos2021raps,huang2024labelrank,huang2025conformal},
and studies class-conditional or conditional coverage and nested families
\citep{ding2024class,shi2024conformal,vovk2012conditional,feldman2021improving,gibbs2023conformal,gupta2022nested}.
Small and structured sets also matter for human use and interpretability
\citep{babbar2022utility,cresswell2024human,zhang2024utility,zhang2024structured}.
Conformal Structured Prediction tests cumulative-score thresholds sequentially for unions of at most $M$ intervals \citep{zhang2024structured}. LMO-CPS exploits label order: one $O(K^2M)$ dynamic program finds shortest regions at every target mass, and each label's minimum inclusion level defines its split conformal score.

\paragraph{Ordinal conformal prediction.}
Ordinal adaptive prediction sets expand from the modal label, while Conformal
Predictions for Ordinal Classification learns unimodal outputs
\citep{lu2022ordinal,dey2023copoc}. Weighted conformal risk control handles
ordinal losses \citep{xu2023wcrc}. Distribution-free ordinal prediction
intervals and ordinal prediction sets use conformal multiple testing to return
contiguous or unrestricted sets \citep{chakraborty2024ops}. Minimum-length
conformal prediction sets and their regularized variant solve the
mode-constrained one-interval problem \citep{mincps2026}. These methods thus
provide either one interval or no finite interval-count budget.

\paragraph{Multimodal and structured regions.}
For continuous responses, density-based conformal methods can return unions of
intervals under multimodality
\citep{izbicki2022cdsplit,sampson2024hpd,tumu2024multimodal}.
Most closely, \citet{gao2025volume} optimize unions with a fixed number of
intervals for real-valued prediction. We instead study a finite ordinal label
line, cardinality, predicted class probabilities and the min-CPS endpoint. Our
method exactly solves every pointwise target, converts the non-nested solution
path into a nested score family, and enforces the chosen interval budget after
calibration.

\section{Setup and Motivation}
\label{sec:setup}

\paragraph{Notation.}
Let the label space be $[K]=\{1,\dots,K\}$ with its natural order and let
$(X,Y)$ be drawn from an unknown distribution on $\mathcal{X}\times[K]$. A
trained probabilistic classifier outputs
$p(x)=(p_1(x),\dots,p_K(x))\in\Delta^{K-1}$, where
$\Delta^{K-1}$ is the probability simplex. Its predicted mode is
$\hat m(x)\in\arg\max_y p_y(x)$, with ties broken by a fixed rule. We assume
nothing about the accuracy or calibration of these predicted class probabilities.

For integers $1\le a\le b\le K$, the label interval $[a,b]$ denotes
$\{a,a+1,\dots,b\}$. Every set $A\subseteq[K]$ has a unique decomposition into maximal disjoint
label intervals, with at least one unselected label between consecutive intervals.
We write $\kappa(A)$ for the number of intervals in this decomposition and
set $\kappa(\varnothing)=0$. For example,
$\{2,3,7\}=[2,3]\cup[7,7]$. Its two intervals are $[2,3]$ and $[7,7]$, so
$\kappa(\{2,3,7\})=2$. For a fixed input $x$,
we call a pointwise optimization \emph{mode-constrained} when it requires the
selected set to contain $\hat m(x)$. We call it \emph{unconstrained}
otherwise. This choice is fixed before calibration. All theoretical guarantees
below apply to either choice.

\paragraph{Interval-budgeted prediction sets.}
Fix a target miscoverage level $\alpha\in(0,1)$. For a fixed budget $M$, the
interval-budgeted population problem is
\begin{equation}
\label{eq:problem}
\begin{aligned}
(\mathcal{P}_M)\quad \min_{C:\,\mathcal{X}\to 2^{[K]}}\ & \mathbb{E}\bigl[|C(X)|\bigr]\\[-1pt]
\mathrm{s.t.}\quad & \mathbb{P}\{Y\in C(X)\}\ge 1-\alpha,\\[-1pt]
& \kappa(C(x))\le M,\ \ \forall x\in\mathcal{X}.
\end{aligned}
\end{equation}
Its feasible class grows monotonically with $M$: at $M{=}1$ it is exactly
the single-interval class targeted by Ordinal APS, COPOC and min-CPS. For
finite $K$, every subset is feasible once $M\ge\lceil K/2\rceil$, which we
denote informally by the unrestricted endpoint $M{=}\infty$. We study the intermediate regime
$1<M<\infty$. An unrestricted feasible class can only improve the oracle optimum. Our
question is how small a valid ordinal set can be when every output must obey a
prescribed finite budget. Equation~\eqref{eq:problem} is the oracle population
target that motivates our design. LMO-CPS does not claim to solve it globally
without access to the true conditional distribution.

\paragraph{Split conformal prediction.}
Let $s:\mathcal{X}\times[K]\to\mathbb{R}\cup\{+\infty\}$ be a score fixed
before calibration. Given $\Dcal=\{(X_i,Y_i)\}_{i=1}^n$, let $\qhat$ be the
$\lceil(1-\alpha)(n+1)\rceil$-th smallest value of
$\{s(X_i,Y_i)\}_{i=1}^n$, with $\qhat=+\infty$ if the index exceeds $n$.
If the calibration pairs and the test pair are exchangeable, then
$\Chat(x)=\{y:s(x,y)\le\qhat\}$ satisfies
$\mathbb{P}\{Y\in\Chat(X)\}\ge1-\alpha$
\citep{vovk2005algorithmic}. The guarantee holds for \emph{any} frozen
score. No structural condition on $\Chat(x)$ is required. Our construction
produces a score in exactly this form. Min-CPS \citep{mincps2026} is the
closest single-interval reference. For each input, it considers intervals that
contain the classifier's highest-probability label. At a requested target predicted probability, it returns
the shortest such interval. A sliding-window algorithm finds that interval in
$O(K)$ time. The released implementation calibrates the mass target
by binary search and returns the interval at that target.

\paragraph{The price of a single interval.}
What a second interval can buy is elementary geometry. Fix $m\le M$ pairwise
separated peaks $I_1,\dots,I_m\subset[K]$ of total width $W=\sum_j|I_j|$,
separated by valleys of total length $G$. Any single interval containing
$\bigcup_j I_j$ must contain the whole convex hull, so it has length at least
$W+G$, whereas the union of the peaks uses $m\le M$ intervals and has length $W$.
The structural saving of $m$ intervals is exactly $G$. This is a geometric statement about
sets rather than a claim about the true label. Whether real labels concentrate
on those peaks strongly enough for the saving to survive calibration is the empirical question in
Section~\ref{sec:experiments}. Proposition~\ref{prop:price} sharpens the
geometry into a two-sided bound.

\section{Proposed LMO-CPS}
\label{sec:method}

\paragraph{Overview.}
We present our new method in three subsections. 
First we use the classifier's predicted probabilities
to construct short candidate sets with at most $M$ intervals. Then we turn
these candidates into a score and calibrate that score for marginal coverage.
Finally, we fill the shortest gaps when needed so the output still contains at
most $M$ intervals.
See Appendix \mbox{Figure~\ref{fig:lmo-pipeline}} for the three stages.

\subsection{Pointwise Minimum-Length Sets}
\label{sec:dp}

\paragraph{Pointwise covering problem.}
Equation~\eqref{eq:problem} is a population target whose exact optimizer depends
on the unknown joint distribution of $(X,Y)$. We therefore first address
predictive efficiency for each fixed input using the classifier probabilities.
Section~\ref{sec:score} later uses held-out labels to obtain marginal coverage.
For a fixed input $x$ and region $B\subseteq[K]$, define its total predicted
probability by
\[
\predprob_x(B)=\sum_{y\in B}p_y(x).
\]
The labels remain in their ordinal order $1<\cdots<K$ and are not reordered by
predicted probability. The feasible family is
\begin{equation}
\label{eq:interval-family}
\family_M=\{B\subseteq[K]:\kappa(B)\le M\}.
\end{equation}
Given a target predicted probability $\tau\in(0,1]$, we solve
\begin{equation}
\label{eq:pointwise}
\begin{aligned}
\min_{B\in\family_M}\quad &|B|\\
\mathrm{s.t.}\quad &\predprob_x(B)\ge\tau.
\end{aligned}
\end{equation}
Here $|B|$ is the number of selected labels, not the ordinal span of $B$.
Here $\tau$ is an internal target for the pointwise construction. It is not the
nominal coverage level $1-\alpha$, which determines the calibration rank in
Section~\ref{sec:score}. The mode-constrained version adds $\hat m(x)\in B$.
At $M{=}1$, that version is the pointwise problem used by min-CPS.

\paragraph{All target levels at once.}
Section~\ref{sec:score} needs to know when each label first enters the pointwise
solution, so we need Equation~\eqref{eq:pointwise} for all $\tau$. Set length
has only the $K+1$ values $\ell=0,1,\ldots,K$. For each length limit, define
\begin{equation}
\label{eq:length-indexed}
\begin{aligned}
R_{M,\ell}(x)
&\in\operatorname*{arg\,max}_{\substack{B\in\family_M\\|B|\le\ell}}
\predprob_x(B),\\
V_M(x,\ell)
&=\predprob_x\bigl(R_{M,\ell}(x)\bigr).
\end{aligned}
\end{equation}
A fixed calibration-independent rule selects one maximizer. At $\ell=0$, we
set the selected region to the empty set and $V_M(x,0)=0$. In the
mode-constrained version this is an initialization sentinel rather than a
feasible nonempty solution. For $\ell\ge1$, the mode-constrained version adds
$\hat m(x)\in B$ to the feasible family. For any $\tau$, the exact answer to
Equation~\eqref{eq:pointwise} is
\begin{equation}
\label{eq:target-region}
R_{M,\,\min\{\ell\in[K]:V_M(x,\ell)\ge\tau\}}(x).
\end{equation}
Thus the $K+1$ length-limited solutions recover the optimum for every target
level.

\paragraph{Dynamic program.}
Algorithm~\ref{alg:dp} fills all length limits in one pass over the ordinal
labels. At each prefix $[k]=\{1,\ldots,k\}$, it maintains a free
table $F$ and an end table $E$. The free table may omit label $k$, while the end
table requires it. This distinction records whether selecting the next label
extends the final interval or starts a new one.

\begin{algorithm}[t]
\caption{DP for Pointwise Min-Length Sets}
\label{alg:dp}
\begin{algorithmic}[1]
\REQUIRE predicted probabilities $p(x)$ and interval budget $M$
\STATE Initialize the free table $F$ and end table $E$
\FOR{$k=1,\ldots,K$}
  \FOR{$m=0,\ldots,M$ and $\ell=0,\ldots,K$}
    \STATE Update $E$: extend the last interval or start a new one 
    
    \STATE Update $F$: omit $k$ or use the best set ending at $k$ \label{algline:update-free}
  \ENDFOR
\ENDFOR
\FOR{$\ell=0,\ldots,K$}
  \STATE Set $V_M(x,\ell)=F_{K,M,\ell}$ and backtrack $R_{M,\ell}(x)$
\ENDFOR
\RETURN $\{V_M(x,\ell),R_{M,\ell}(x)\}_{\ell=0}^{K}$
\end{algorithmic}
\end{algorithm}

\paragraph{State updates.}
For $k\in\{0,\ldots,K\}$, $m\in\{0,\ldots,M\}$, and
$\ell\in\{0,\ldots,K\}$, the two table values are
\begin{align*}
F_{k,m,\ell}
&=\max_{\substack{B\subseteq[k]\\\kappa(B)\le m,\ |B|\le\ell}}
\predprob_x(B),\\
E_{k,m,\ell}
&=\max_{\substack{B\subseteq[k]\\\kappa(B)\le m,\ |B|\le\ell\\k\in B}}
\predprob_x(B).
\end{align*}
To update $E$, selecting $k$ either extends an interval that ends at $k-1$ or
starts a new interval after omitting $k-1$:
\begin{equation}
\label{eq:dp-end}
E_{k,m,\ell}
=
p_k(x)+\max\left\{
E_{k-1,m,\ell-1},
F_{k-2,m-1,\ell-1}
\right\}.
\end{equation}
To update $F$, the best region either omits $k$ or uses the best region ending
at $k$:
\begin{equation}
\label{eq:dp-prefix}
F_{k,m,\ell}
=
\max\left\{
F_{k-1,m,\ell},
E_{k,m,\ell}
\right\}.
\end{equation}
After the final update, $F_{K,M,\ell}=V_M(x,\ell)$, and backtracking recovers
$R_{M,\ell}(x)$. Boundary states, plateau reuse, deterministic ties, and the
mode-constrained extension are given in Appendix~\ref{app:impl}. The recurrence
proof is in Appendix~\ref{app:proofs}.

\begin{theorem}[Exactness and complexity]
\label{thm:dp}
For every input $x$, Algorithm~\ref{alg:dp} computes $V_M(x,\ell)$ and
$R_{M,\ell}(x)$ for every $\ell\in\{0,1,\ldots,K\}$. Equation~\eqref{eq:target-region}
therefore returns an exact pointwise minimum-length region for every target
$\tau\in(0,1]$. The time and space complexity are $O(K^2M)$. The
mode-constrained version has the same order of complexity. At $M{=}1$, one
fixed target can instead be solved in $O(K)$ by the min-CPS sliding-window
algorithm.
\end{theorem}

\subsection{Conformal Calibration}
\label{sec:score}

\paragraph{From pointwise to marginal coverage.}
Section~\ref{sec:dp} uses only predicted probabilities, so its pointwise
solutions do not yet satisfy the marginal constraint in
Equation~\eqref{eq:problem}. The target $\tau$ indexes these pointwise
solutions, while $1-\alpha$ is the user-specified nominal coverage level. Split
CP uses held-out labels to choose a threshold on one fixed scalar score. The
resulting threshold $\qhat$ is data-dependent and is not generally equal to
$1-\alpha$ or to a prechosen $\tau$. The pointwise regions cannot be
thresholded directly because they need not be nested, as shown next.

\begin{proposition}[Optimal regions need not be nested]
\label{prop:nonnested}
There exist an input $x$, a budget $M{=}2$, and two length budgets
$\ell_1<\ell_2$ such that both regions are unique but
\[
R_{M,\ell_1}(x)\not\subseteq R_{M,\ell_2}(x).
\]
Consequently, the regions returned by Equation~\eqref{eq:target-region} need
not be nested as the target $\tau$ increases. A six-label construction is
given in Appendix~\ref{app:proofs}.
\end{proposition}

The proposition rules out using $\tau$ itself as a conformal threshold. We
instead turn the same solution path into one scalar score whose sublevel sets
are nested.

\paragraph{Minimum inclusion level.}
For a candidate label $y$, define
\begin{equation}
\label{eq:score}
\score_M(x,y)
=
\min_{\substack{\ell\in[K]\\y\in R_{M,\ell}(x)}}
V_M(x,\ell-1),
\end{equation}
with value $+\infty$ if no such $\ell$ exists. We call
$\score_M(x,y)$ the \emph{minimum inclusion level}. It is the infimum of the
target levels at which the target-level solution contains $y$. If $y$ first
appears at length $\ell$, that region becomes active immediately above
$V_M(x,\ell-1)$, which explains Equation~\eqref{eq:score}. The score therefore
comes directly from the pointwise optimization rather than from a separate
heuristic.

\paragraph{Nested score sets.}
For any threshold $q\in\mathbb R\cup\{+\infty\}$, define
\begin{equation}
\label{eq:chat}
C_M^{q}(x)=\{y\in[K]:\score_M(x,y)\le q\}.
\end{equation}
These sets are nested automatically:
\[
q_1\le q_2
\quad\Longrightarrow\quad
C_M^{q_1}(x)\subseteq C_M^{q_2}(x).
\]
The score set keeps a label after its first appearance, even if a later
pointwise optimum omits it. This cumulative closure converts the non-nested
optimal regions into a family that ordinary split conformal prediction can
calibrate.

\paragraph{Split conformal calibration.}
For the calibration set $\Dcal$ of size $n$, let $\qhat$ be the
$\lceil(n+1)(1-\alpha)\rceil$-th smallest element of
\[
\{\score_M(X_1,Y_1),\ldots,\score_M(X_n,Y_n),+\infty\}.
\]
The calibrated score set is $C_M^{\qhat}(x)$.

\begin{theorem}[Coverage of the calibrated set, \citealp{vovk2005algorithmic}]
\label{thm:coverage}
Condition on $\Dtrain$, $\Dtune$, and all randomness used to train the
classifier and select the score construction. Suppose the resulting score
$\score_M$ is fixed before $\Dcal$ is observed, and suppose the calibration
pairs and the test pair are exchangeable. Then
\[
\mathbb{P}\{Y\in C_M^{\qhat}(X)\}\ge1-\alpha.
\]
If the calibration and test scores are almost surely distinct, then
\[
\mathbb{P}\{Y\in C_M^{\qhat}(X)\}
\le1-\alpha+\frac{1}{n+1}.
\]
\end{theorem}

The classifier's predicted probabilities determine the score ordering. The
held-out labels determine the conformal threshold. The result requires
exchangeability only. It does not require calibrated class probabilities,
unimodality, or radial monotonicity.

\begin{proposition}[Min-CPS endpoint]
\label{prop:reduction}
At $M{=}1$, imposing the mode constraint in
Equation~\eqref{eq:length-indexed} makes the target rule in
Equation~\eqref{eq:target-region} return the same minimum interval length as
min-CPS for every $\tau$. With the same tie rule, both select the same
interval at each target. Applying the same entry score, calibration quantile,
and inclusion rule to these intervals on the same split yields identical predictors.
\end{proposition}

\subsection{Enforcing the Interval Budget}
\label{sec:projection}

Calibration solves the coverage problem but can create a new shape problem.
Every pointwise region $R_{M,\ell}(x)$ contains at most $M$ intervals. In
contrast, $C_M^q(x)$ retains labels accumulated from several such regions.
Those labels can occupy more than $M$ separated intervals. Therefore the
calibrated set $C_M^{\qhat}(x)$ need not belong to the original
$M$-interval family.

We restore the budget by adding labels rather than deleting them. Deleting a
calibrated label could remove the true label and invalidate coverage. Adding
labels preserves every calibrated inclusion event.

\paragraph{Shortest-gap completion.}
Let a set $C\subseteq[K]$ have $r$ maximal intervals. If $r\le M$, define
$\Pi_M(C)=C$. If $r>M$, let the $r-1$ interior gaps have lengths
$g_1,\ldots,g_{r-1}$. Fill the $r-M$ shortest gaps, with a fixed rule for
ties, and denote the resulting set by $\Pi_M(C)$.

\begin{proposition}[Smallest budget-feasible superset]
\label{prop:projection}
For every $C\subseteq[K]$, $\Pi_M(C)$ is a minimum-cardinality superset of
$C$ among all sets containing at most $M$ intervals.
\end{proposition}

The final LMO-CPS predictor is
\begin{equation}
\label{eq:deployed}
\widehat C_M(x)=\Pi_M\bigl(C_M^{\qhat}(x)\bigr).
\end{equation}

\begin{theorem}[Coverage and interval budget]
\label{thm:deployed}
Under the conditions of Theorem~\ref{thm:coverage}, the final predictor
satisfies
\[
\begin{aligned}
\mathbb{P}\{Y\in\widehat C_M(X)\}&\ge1-\alpha,\\
\kappa\bigl(\widehat C_M(x)\bigr)&\le M
\quad\text{for every }x.
\end{aligned}
\]
\end{theorem}

Projection only adds labels, so it preserves the calibrated coverage event.
Proposition~\ref{prop:projection} makes it the smallest superset completion
that restores the interval budget. Appendix Proposition~\ref{prop:price}
bounds the additional length caused by a finite budget.

\section{Experiments}
\label{sec:experiments}

We evaluate coverage and prediction-set size at $\alpha{=}0.1$ over $10$
identical folds. A frozen label-free diagnostic scores each $p(x)$ by its two highest modes
$\pi_1,\pi_2$: the lower-mode height $h_2$, the separation
$\delta=|\pi_1-\pi_2|$, and the interior valley $v$. We call $p(x)$
\emph{strongly multimodal} when $\delta\ge\delta_0$, $h_2\ge h_0$ and
$1-v/h_2\ge d_0$; \emph{weakly multimodal} when it has two modes but a
threshold fails; and \emph{unimodal} otherwise. The thresholds
$(\delta_0,h_0,d_0)$ and the peak-pruning rule are fixed a priori, with values
in Appendix~\ref{app:expsetup}. These strata only interpret where gains occur.

\subsection{Setup}
\label{sec:setup-exp}

\paragraph{Datasets.}
We use six benchmarks. Four come from min-CPS: UTKFace
\citep{kang2019utkface} ($K{=}111$), IMDB-WIKI
\citep{rothe2015imdb} ($K{=}101$), Avocado Price
\citep{kiggins2018avocado} ($K{=}33$), and Electric Motor Temperature
\citep{kirchgessner2018motor} ($K{=}107$). We add DEW for date estimation
\citep{muller2017dew} ($K{=}70$) and Flight Price
\citep{bathwal2022flight} ($K{=}56$), whose economy and business fares form
separated clusters. The strongly multimodal share ranges from $0.0\%$ on
IMDB-WIKI to $82.6\%$ on Avocado (Appendix Table~\ref{tab:strata}). We use
released or precomputed probability vectors. DEW and Flight Price use our own
backbones, whose architecture and calibration are reported in Appendix
Table~\ref{tab:datasets}.

\paragraph{Baselines.}
We rerun all ordinal-CP baselines on identical folds. They include Naive CDF,
Ordinal APS \citep{lu2022ordinal}, WCRC \citep{xu2023wcrc}, min-CPS and
min-RCPS \citep{mincps2026}, and the marginal OPI and OPS procedures of
\citet{chakraborty2024ops}. Conditional variants target a different guarantee
and are not used as marginal-efficiency comparators. Under the original min-CPS protocol,
our implementation reproduces its published set sizes within $0.01$ labels (Appendix
Table~\ref{tab:repro}). Naive CDF, Ordinal APS, and WCRC agree with published
values within $1\%$. COPOC \citep{dey2023copoc} requires a learned
unimodality module and cannot be applied to probability vectors alone.

\paragraph{Evaluation metrics.}
For each method, let $\Chat$ denote its final test-time prediction set. On
$\Dtest$ we report empirical coverage, average prediction-set size
\[
\frac{1}{|\Dtest|}\sum_{(X_i,Y_i)\in\Dtest}|\Chat(X_i)|,
\]
and average interval count
\[
\frac{1}{|\Dtest|}\sum_{(X_i,Y_i)\in\Dtest}
\kappa\bigl(\Chat(X_i)\bigr).
\]
The last metric is controlled by the interval budget and is not revealed by
cardinality alone.

\begin{table*}[!t]
\centering
\footnotesize
\setlength{\tabcolsep}{3pt}
\resizebox{\textwidth}{!}{%
\begin{tabular}{@{}lcccccc@{}}
\toprule
& Avocado Price & Flight Price & DEW & UTKFace & Temperature & IMDB-WIKI \\
Method & $\rho_{\mathrm{mm}}{=}82.6\%$ & $\rho_{\mathrm{mm}}{=}17.9\%$ & $\rho_{\mathrm{mm}}{=}29.1\%$ & $\rho_{\mathrm{mm}}{=}7.7\%$ & $\rho_{\mathrm{mm}}{=}5.7\%$ & $\rho_{\mathrm{mm}}{=}0.0\%$ \\
& $M^{\star}{=}4$ & $M^{\star}{=}3$ & $M^{\star}{=}3$ & $M^{\star}{=}1$ & $M^{\star}{=}1$ & $M^{\star}{=}1$ \\
\midrule
Ordinal APS   & $15.20_{\pm.10}$ $(.904)$ & $3.12_{\pm.06}$ $(.899)$ & $20.77_{\pm.30}$ $(.901)$ & $32.08_{\pm.66}$ $(.904)$ & $5.37_{\pm.05}$ $(.902)$ & $29.17_{\pm.42}$ $(.903)$ \\
OPI-marginal  & $9.39_{\pm.08}$ $(.924)$ & $2.42_{\pm.05}$ $(.932)$ & $34.29_{\pm.27}$ $(.975)$ & $40.31_{\pm.70}$ $(.964)$ & $8.53_{\pm.10}$ $(.987)$ & $28.85_{\pm.47}$ $(.904)$ \\
min-CPS       & $9.16_{\pm.07}$ $(.905)$ & $1.87_{\pm.02}$ $(.900)$ & $20.28_{\pm.32}$ $(.903)$ & $29.73_{\pm.41}$ $(.903)$ & $5.09_{\pm.05}$ $(.902)$ & $\mathbf{28.20}_{\pm.41}$ $(.903)$ \\
min-RCPS      & $9.03_{\pm.08}$ $(.906)$ & $1.87_{\pm.02}$ $(.899)$ & $20.28_{\pm.32}$ $(.903)$ & $29.73_{\pm.41}$ $(.903)$ & $\mathbf{5.01}_{\pm.04}$ $(.902)$ & $28.26_{\pm.43}$ $(.903)$ \\
\textbf{LMO-CPS} ($M{=}1$) & $9.16_{\pm.11}$ $(.907)$ & $1.89_{\pm.03}$ $(.899)$ & $20.12_{\pm.31}$ $(.902)$ & $\mathbf{29.59}_{\pm.44}$ $(.904)$ & $5.22_{\pm.06}$ $(.900)$ & $29.16_{\pm.40}$ $(.904)$ \\
\textbf{LMO-CPS} ($M{=}M^{\star}$) & $\mathbf{6.85}_{\pm.04}$ $(.908)$ & $\mathbf{1.60}_{\pm.03}$ $(.900)$ & $\mathbf{18.92}_{\pm.36}$ $(.903)$ & $29.69_{\pm.61}$ $(.904)$ & $5.22_{\pm.06}$ $(.900)$ & $29.11_{\pm.42}$ $(.904)$ \\
\midrule
\emph{Reduction vs.\ best of 3 legacy baselines} & $55.0\%\downarrow^{\dagger}$ & $17.1\%\downarrow^{\dagger}$ & $8.9\%\downarrow^{\dagger}$ & $7.4\%\downarrow^{\dagger}$ & $2.7\%\downarrow^{\dagger}$ & $0.2\%\downarrow$ \\
\emph{Reduction vs.\ min-CPS} & $25.2\%\downarrow^{\dagger}$ & $14.6\%\downarrow^{\dagger}$ & $6.7\%\downarrow^{\dagger}$ & $0.1\%\downarrow$ & $2.6\%\uparrow^{\dagger}$ & $3.2\%\uparrow^{\dagger}$ \\
\bottomrule
\end{tabular}%
}
\caption{Mean prediction set size ($\pm$ standard deviation) and coverage (in parentheses) over 10 matched folds at $\alpha=0.1$. $\rho_{\mathrm{mm}}$ is the fraction of strongly multimodal test inputs. The $M^\star$ row uses the budget selected on each fold, and the header shows the most frequently selected budget. Bold marks the smallest mean set size among methods with near-nominal coverage. The best legacy baseline is the method with the smallest mean set size among Naive CDF, Ordinal APS, and WCRC with coverage $\geq 0.89$. We used Holm's correction to adjust the $p$-values across all 12 paired comparisons, keeping the probability of falsely declaring any difference at or below 5\%. After correction, 10 of the 12 comparisons remained significant (adjusted $p<0.05$), as marked by $\dagger$ in the bottom two rows (Table~\ref{tab:paired-holm}).}
\label{tab:main}
\end{table*}

\paragraph{Protocol.}
We use four disjoint splits and fix the classifier on $\Dtrain$.
Only $M{=}1$ requires the modal label. Users may fix $M$ (e.g., 1 or 2) before calibration. With no prescribed budget on these benchmarks, we compare $M\in\{1,\dots,4\}$ on $\Dtune$. Each candidate is
independently calibrated and evaluated within $\Dtune$ and assigned estimated
mean projected size $\widehat L_M$. We select
\[
M^\star=\min\bigl\{M:\widehat L_M\le1.01\min_{m\in\{1,\dots,4\}}\widehat L_m\bigr\},
\]
then freeze it. $\Dcal$ computes the final $\qhat$, and $\Dtest$ evaluates.
The same split roles apply to every method, and no baseline uses
$\Dtune\cup\Dcal$ for final calibration. Split sizes, conformal resolution,
and per-trial $M^\star$ frequencies are in Appendix
Tables~\ref{tab:datasets} and~\ref{tab:selfreq}.

\subsection{Results}
\label{sec:results}

\paragraph{Main comparison.}
LMO-CPS achieved $.900$--$.908$ coverage with sets $15.2\%$ smaller on average than the best legacy baseline ($55.0\%$ on Avocado, Table~\ref{tab:main}). OPI gave larger sets at higher coverage on five datasets. Tuning favored $M{=}1$ on Temperature (10/10 folds), UTKFace (9/10), and IMDB-WIKI (7/10). Relative to min-CPS, sizes changed by $+2.6\%$, $-0.1\%$ (nonsignificant), and $+3.2\%$, respectively. At $M{=}1$, released min-CPS calibrates mass and selects the leftmost shortest interval. LMO-CPS calibrates entry scores and selects the highest-mass shortest interval. Exhaustive search matched the DP on every test input. Multiple intervals cut size versus min-CPS by $25.2\%$ on Avocado, $14.6\%$ on Flight Price, and $6.7\%$ on DEW.

\paragraph{Multimodal regimes.}
The same three datasets also have the largest strongly multimodal shares
(Appendix Table~\ref{tab:strata}). On Flight Price, the strongly multimodal
stratum has coverage $0.775$ for LMO-CPS and $0.830$ for min-CPS. The raw
$40.8\%$ size difference is therefore descriptive rather than a
matched-coverage efficiency claim. Our theoretical guarantee remains
marginal. Stratum-specific validity would require separate calibration within
prespecified strata with sufficient calibration data. The label-free
stratifier is used only to interpret where the global gains occur.

\begin{table}[!t]
\centering
\footnotesize
\setlength{\tabcolsep}{3pt}
\resizebox{\columnwidth}{!}{%
\begin{tabular}{@{}llcc@{}}
\toprule
Dataset & Method & Set size (coverage) & Intervals \\
\midrule
Avocado Price & \textbf{LMO-CPS} & $6.85_{\pm.04}$ $(.908)$ & $\mathbf{3.42}$ \\
 & OPS-marginal & $\mathbf{6.702} \pm 0.066$ $(.907)$ & $3.60$ \\
 & Projected OPS & $6.94$ $(.907)$ & \textemdash \\
\cmidrule(l){2-4}
Flight Price & \textbf{LMO-CPS} & $1.60_{\pm.03}$ $(.900)$ & $1.25$ \\
 & OPS-marginal & $\mathbf{1.531} \pm 0.020$ $(.900)$ & $1.25$ \\
 & Projected OPS & $1.55$ $(.901)$ & \textemdash \\
\cmidrule(l){2-4}
DEW & \textbf{LMO-CPS} & $18.92_{\pm.360}$ $(.903)$ & $\mathbf{2.10}$ \\
 & OPS-marginal & $\mathbf{18.186} \pm 0.247$ $(.901)$ & $6.24$ \\
 & Projected OPS & $24.80$ $(.945)$ & \textemdash \\
\cmidrule(l){2-4}
UTKFace & \textbf{LMO-CPS} & $29.69_{\pm.611}$ $(.904)$ & $\mathbf{1.16}$ \\
 & OPS-marginal & $\mathbf{28.130} \pm 0.639$ $(.903)$ & $7.22$ \\
 & Projected OPS & $39.63$ $(.962)$ & \textemdash \\
\cmidrule(l){2-4}
Temperature & \textbf{LMO-CPS} & $\mathbf{5.225} \pm 0.057$ $(.900)$ & $\mathbf{1.00}$ \\
 & OPS-marginal & $6.10_{\pm.114}$ $(.900)$ & $2.23$ \\
 & Projected OPS & $8.53$ $(.987)$ & \textemdash \\
\cmidrule(l){2-4}
IMDB-WIKI & \textbf{LMO-CPS} & $29.11_{\pm.420}$ $(.904)$ & $1.01$ \\
 & OPS-marginal & $\mathbf{28.770} \pm 0.445$ $(.904)$ & $1.01$ \\
 & Projected OPS & $28.82$ $(.904)$ & \textemdash \\
\bottomrule
\end{tabular}%
}
\caption{Mean size (coverage) and mean interval count over ten matched folds at $\alpha{=}0.1$. Bold marks the smaller value for LMO-CPS versus raw OPS \citep{chakraborty2024ops}. Projected OPS fills shortest gaps to each fold's LMO-CPS budget $M^\star$. Dashes mark unreported counts.}
\label{tab:multiinterval}
\end{table}

\paragraph{Length penalty versus interval budget.}
min-RCPS adds a length penalty $-\lambda\,\ell$ to min-CPS's single
mode-anchored interval, with $\lambda$ tuned per fold on $\Dtune$ over the
paper's full grid, including $\lambda{=}0$. The penalty shortens the interval
but cannot divide it, so it helps only when the extra length is a removable
tail rather than internal gaps forced by contiguity. On Avocado and Temperature
the mass sits in one compact core with a thin tail, so a positive $\lambda$
trims it and tuning selects $\lambda{>}0$. DEW instead spreads its mass over
several separated peaks, and a single interval covering them must also span the
low-mass gaps; raising $\lambda$ cannot remove these gaps and only drops a peak,
so tuning returns $\lambda{=}0$ and min-RCPS coincides with min-CPS.
UTKFace also selected $\lambda{=}0$. LMO-CPS
spends up to $M^{\star}$ intervals to keep the high-mass regions and omit the
gaps, cutting the DEW set from $20.3$ labels (both min-CPS and tuned min-RCPS)
to $18.9$.

\paragraph{OPS comparison.}
Table~\ref{tab:multiinterval} compares LMO-CPS with unrestricted OPS \citep{chakraborty2024ops}.
We calibrated OPS on identical probabilities and folds at 90\% and projected without recalibrating. LMO-CPS stayed closer to target with $23.7\%$, $25.1\%$, and $38.7\%$ fewer labels on DEW, UTKFace, and Temperature, respectively. Projected OPS was slightly smaller at similar coverage on Flight Price and IMDB-WIKI.
 Unrestricted OPS matches our set size within a few percent on all datasets except Temperature but
has no finite interval budget. It averages $6.24$ intervals on DEW and $7.22$
on UTKFace, compared with $2.10$ and $1.16$ for LMO-CPS. Its pooled threshold
does not use label adjacency, so permuting the ordinal axis does not change
the selected labels. OPS is nearly contiguous on IMDB-WIKI and Flight Price.
The difference is that LMO-CPS controls the interval count for every input.
On Temperature, it is better on both axes, with $5.22$ labels in $1.00$
intervals against $6.10$ labels in $2.23$ intervals. Projection to the selected budget increased mean size by at most $0.11\%$. On Avocado, Flight Price, and DEW, forcing one interval with the same score
and calibration costs $38\%$ to $53\%$ of the unprojected set and a comparable
fraction of the deployed set. Appendix Table~\ref{tab:projection} gives the
full projection results. Table~\ref{tab:kappatails} gives interval-count tails and violation rates.

\paragraph{Budget selection.}
A larger pointwise family need not produce a smaller calibrated set because
each budget has its own conformal threshold. On Temperature, fixed $M{=}2$
increases set size by $4.4\%$ over $M{=}1$ on $\Dtune$ (Appendix~\ref{app:expresults}). Table~\ref{tab:ablation} gives separately calibrated test means. Keeping $M{=}1$ among the candidates allows
tuning to avoid this loss.

\begin{table}[!t]
\centering
\footnotesize
\setlength{\tabcolsep}{4pt}
\resizebox{\columnwidth}{!}{%
\begin{tabular}{@{}llcccc@{}}
\toprule
& & \multicolumn{2}{c}{Avocado ($82.6\%$)} & \multicolumn{2}{c}{IMDB-WIKI ($0.0\%$)} \\
\cmidrule(lr){3-4}\cmidrule(l){5-6}
$\alpha$ & Method & Cov. & Size & Cov. & Size \\
\midrule
$0.10$ & Ordinal APS & $.904$ & $15.20$ & $.903$ & $29.17$ \\
 & min-CPS & $.905$ & $9.16$ & $.903$ & $\mathbf{28.20}$ \\
 & min-RCPS & $.906$ & $9.03$ & $.903$ & $28.26$ \\
 & \textbf{LMO-CPS} & $.908$ & $\mathbf{6.85}$ & $.904$ & $29.11$ \\
\midrule
$0.05$ & Ordinal APS & $.953$ & $16.76$ & $.952$ & $36.68$ \\
 & min-CPS & $.954$ & $10.72$ & $.953$ & $\mathbf{35.94}$ \\
 & min-RCPS & $.954$ & $10.76$ & $.953$ & $36.01$ \\
 & \textbf{LMO-CPS} & $.954$ & $\mathbf{8.35}$ & $.952$ & $36.68$ \\
\midrule
$0.01$ & Ordinal APS & $.991$ & $19.75$ & $.990$ & $54.23$ \\
 & min-CPS & $.991$ & $14.94$ & $.990$ & $\mathbf{53.32}$ \\
 & min-RCPS & $.991$ & $14.83$ & $.990$ & $53.32$ \\
 & \textbf{LMO-CPS} & $.991$ & $\mathbf{11.63}$ & $.990$ & $54.19$ \\
\bottomrule
\end{tabular}%
}
\caption{Ten-trial means by miscoverage level. Headers give the strongly multimodal shares. Bold marks the smallest mean size at each $\alpha$.}
\label{tab:alpha}
\end{table}

\paragraph{Varying $\alpha$.}
On Avocado, LMO-CPS reduces
set size relative to min-RCPS by $24.1\%$, $22.4\%$, and $21.6\%$ at
$\alpha{=}0.10, 0.05, 0.01$. The multi-interval gain remains positive as the
requested coverage becomes more stringent, although it narrows moderately.
On IMDB-WIKI, LMO-CPS does not improve over min-CPS. These are empirical sensitivity
results rather than a monotonicity consequence of
Proposition~\ref{prop:price}.

\paragraph{DP verification.}
Exhaustive enumeration for $K\le12$ and $M\in\{1,2,3\}$, with and without
the mode constraint, matches every DP value and selected region. Across the
six benchmarks, seven target levels and $1{,}500$ inputs per dataset give
$63{,}000$ reconstructions with zero constraint or length-optimality violations.
At $M{=}2$, single-core DP time per input divided by $K^2$ was $19.4$--$20.1$\,$\mu$s (Table~\ref{tab:runtime}). Appendix~\ref{app:expresults} compares DP and classifier times at the selected budgets.

\section{Conclusion}
\label{sec:conclusion}

We introduced LMO-CPS, an ordinal conformal predictor with an explicit
interval budget. One $O(K^2M)$ pass computes shortest pointwise regions for all
target predicted probabilities. Because this path need not be nested, already
at $M{=}2$, we calibrate minimum inclusion levels instead. Split conformal gives
finite-sample marginal coverage, and a minimum-cardinality superset projection
restores the interval budget. Exact length optimality applies to the pointwise
regions. Calibration guarantees marginal coverage, and projection also enforces the interval budget.
Across six benchmarks, LMO-CPS reduces set size by $15.2\%$ on average
and up to $55.0\%$ against the best of Naive CDF, Ordinal APS, and
WCRC on each dataset. On the three datasets
with substantial multimodality, it reduces size by $6.7\%$-$25.2\%$ relative
to min-CPS. On DEW, it averages $2.10$ intervals versus $6.24$ for OPS while
enforcing its selected budget on every input.
With mode anchoring at $M{=}1$, LMO-CPS recovers the min-CPS pointwise objective. A
single budget parameter spans the mode-anchored interval through to the
unrestricted multi-interval regime while preserving finite-sample coverage
throughout.

Whether the final sets minimize expected size under both constraints remains open. Coverage fell below target for strongly multimodal Flight Price inputs. Faster algorithms for large label spaces could reduce the $O(K^2M)$ cost per input.

\section*{Acknowledgments}

The authors gratefully acknowledge the in part support by the USDA-NIFA funded AgAID Institute
award 2021-67021-35344, and the NSF grant CNS-2312125, IIS-2443828, DUE-2519063.
The views expressed are those of
the authors and do not reflect the official policy or position of the USDA-NIFA and NSF.

We used ChatGPT to edit the manuscript and prepare the workflow diagram,
and Claude Code to cross-check reported results against experiment logs.

\bibliography{aaai2027}

@book{vovk2005algorithmic,
  title     = {Algorithmic Learning in a Random World},
  author    = {Vovk, Vladimir and Gammerman, Alexander and Shafer, Glenn},
  year      = {2005},
  publisher = {Springer}
}

@article{shafer2008tutorial,
  title   = {A Tutorial on Conformal Prediction},
  author  = {Shafer, Glenn and Vovk, Vladimir},
  journal = {Journal of Machine Learning Research},
  volume  = {9},
  pages   = {371--421},
  year    = {2008}
}

@inproceedings{papadopoulos2002inductive,
  title     = {Inductive Confidence Machines for Regression},
  author    = {Papadopoulos, Harris and Proedrou, Kostas and Vovk, Volodya and Gammerman, Alex},
  booktitle = {European Conference on Machine Learning (ECML)},
  year      = {2002}
}

@article{angelopoulos2023gentle,
  title   = {Conformal Prediction: A Gentle Introduction},
  author  = {Angelopoulos, Anastasios N. and Bates, Stephen},
  journal = {Foundations and Trends in Machine Learning},
  volume  = {16},
  number  = {4},
  year    = {2023}
}

@inproceedings{romano2020classification,
  title     = {Classification with Valid and Adaptive Coverage},
  author    = {Romano, Yaniv and Sesia, Matteo and Cand{\`e}s, Emmanuel},
  booktitle = {Advances in Neural Information Processing Systems (NeurIPS)},
  year      = {2020}
}

@inproceedings{angelopoulos2021raps,
  title     = {Uncertainty Sets for Image Classifiers Using Conformal Prediction},
  author    = {Angelopoulos, Anastasios N. and Bates, Stephen and Malik, Jitendra and Jordan, Michael I.},
  booktitle = {International Conference on Learning Representations (ICLR)},
  year      = {2021}
}

@inproceedings{lu2022ordinal,
  title     = {Improving Trustworthiness of {AI} Disease Severity Rating in Medical Imaging with Ordinal Conformal Prediction Sets},
  author    = {Lu, Charles and Angelopoulos, Anastasios N. and Pomerantz, Stuart},
  booktitle = {Medical Image Computing and Computer Assisted Intervention (MICCAI)},
  year      = {2022}
}

@article{mincps2026,
  title   = {Minimum-Length Conformal Prediction Sets for Ordinal Classification},
  author  = {Zhang, Zijian and Chen, Xinyu and Shi, Yuanjie and Ma, Liyuan Lillian and Xu, Zifan and Yan, Yan},
  journal = {Proceedings of the AAAI Conference on Artificial Intelligence},
  volume  = {40},
  number  = {34},
  pages   = {28662--28670},
  year    = {2026},
  doi     = {10.1609/aaai.v40i34.40098}
}

@inproceedings{chakraborty2024ops,
  title     = {Distribution-free Conformal Prediction for Ordinal Classification},
  author    = {Chakraborty, Subhrasish and Tyagi, Chhavi and Qiao, Haiyan and Guo, Wenge},
  booktitle = {Proceedings of the Thirteenth Symposium on Conformal and Probabilistic Prediction with Applications (COPA)},
  series    = {Proceedings of Machine Learning Research},
  volume    = {230},
  pages     = {120--139},
  year      = {2024}
}

@article{izbicki2022cdsplit,
  title   = {{CD}-split and {HPD}-split: Efficient Conformal Regions in High Dimensions},
  author  = {Izbicki, Rafael and Shimizu, Gilson and Stern, Rafael B.},
  journal = {Journal of Machine Learning Research},
  volume  = {23},
  number  = {87},
  pages   = {1--32},
  year    = {2022}
}

@misc{sampson2024hpd,
  title         = {Flexible Conformal Highest Predictive Conditional Density Sets},
  author        = {Sampson, Max and Chan, Kung-Sik},
  year          = {2024},
  eprint        = {2406.18052},
  archivePrefix = {arXiv},
  primaryClass  = {stat.ME}
}

@inproceedings{tumu2024multimodal,
  title     = {Multi-Modal Conformal Prediction Regions by Optimizing Convex Shape Templates},
  author    = {Tumu, Renukanandan and Cleaveland, Matthew and Mangharam, Rahul and Pappas, George J. and Lindemann, Lars},
  booktitle = {Learning for Dynamics and Control Conference (L4DC)},
  series    = {Proceedings of Machine Learning Research},
  volume    = {242},
  year      = {2024}
}

@article{gupta2022nested,
  title   = {Nested Conformal Prediction and Quantile Out-of-Bag Ensemble Methods},
  author  = {Gupta, Chirag and Kuchibhotla, Arun K. and Ramdas, Aaditya K.},
  journal = {Pattern Recognition},
  volume  = {127},
  pages   = {108496},
  year    = {2022},
  doi     = {10.1016/j.patcog.2021.108496}
}

@misc{kang2019utkface,
  author       = {Kang, J.},
  title        = {{UTKFace} Dataset (Kaggle version)},
  year         = {2019},
  howpublished = {\url{https://www.kaggle.com/datasets/jangedoo/utkface-new/data}},
  note         = {Accessed: 2026-07-13}
}

@misc{kiggins2018avocado,
  author       = {Kiggins, J.},
  title        = {Avocado Prices},
  year         = {2018},
  howpublished = {\url{https://www.kaggle.com/datasets/neuromusic/avocado-prices}},
  note         = {Accessed: 2026-07-13}
}

@misc{kirchgessner2018motor,
  author       = {Kirchgessner, W.},
  title        = {Electric Motor Temperature},
  year         = {2018},
  howpublished = {\url{https://www.kaggle.com/datasets/wkirgsn/electric-motor-temperature}},
  note         = {Accessed: 2026-07-13}
}

@inproceedings{rothe2015imdb,
  author    = {Rothe, R. and Timofte, R. and Van Gool, L.},
  title     = {{DEX}: Deep {EX}pectation of Apparent Age from a Single Image},
  booktitle = {IEEE International Conference on Computer Vision Workshops (ICCVW)},
  year      = {2015}
}

@inproceedings{xu2023wcrc,
  author    = {Xu, Y. and Guo, W. and Wei, Z.},
  title     = {Conformal Risk Control for Ordinal Classification},
  booktitle = {Proceedings of the Thirty-Ninth Conference on Uncertainty in Artificial Intelligence (UAI)},
  pages     = {2346--2355},
  year      = {2023}
}

@inproceedings{muller2017dew,
  author    = {M{\"u}ller, E. and Springstein, M. and Ewerth, R.},
  title     = {``When Was This Picture Taken?'' -- Image Date Estimation in the Wild},
  booktitle = {Advances in Information Retrieval (ECIR)},
  pages     = {619--625},
  year      = {2017}
}

@misc{bathwal2022flight,
  author       = {Bathwal, S.},
  title        = {Flight Price Prediction},
  year         = {2022},
  howpublished = {\url{https://www.kaggle.com/datasets/shubhambathwal/flight-price-prediction}},
  note         = {Accessed: 2026-07-13}
}

@inproceedings{dey2023copoc,
  title     = {Conformal Prediction Sets for Ordinal Classification},
  author    = {Dey, Prasenjit and Merugu, Srujana and Kaveri, Sivaramakrishnan R.},
  booktitle = {Advances in Neural Information Processing Systems 36 (NeurIPS 2023)},
  year      = {2023}
}

@article{WangSurvey2025,
  title   = {A Survey on Ordinal Regression: Applications, Advances, and Prospects},
  author  = {Wang, Jinhong and Chen, Jintai and Liu, Jian and Tang, Dongqi and Chen, Danny Z. and Wu, Jian},
  journal = {arXiv preprint arXiv:2503.00952},
  year    = {2025}
}

@article{gutierrez2015ordinal,
  title   = {Ordinal Regression Methods: Survey and Experimental Study},
  author  = {Guti{\'e}rrez, Pedro Antonio and P{\'e}rez-Ortiz, Mar{\'i}a and S{\'a}nchez-Monedero, Javier and Fern{\'a}ndez-Navarro, Francisco and Herv{\'a}s-Mart{\'i}nez, C{\'e}sar},
  journal = {IEEE Transactions on Knowledge and Data Engineering},
  volume  = {28},
  number  = {1},
  pages   = {127--146},
  year    = {2016},
  doi     = {10.1109/TKDE.2015.2457911}
}

@article{pedregosa2017consistency,
  title   = {On the Consistency of Ordinal Regression Methods},
  author  = {Pedregosa, Fabian and Bach, Francis and Gramfort, Alexandre},
  journal = {Journal of Machine Learning Research},
  volume  = {18},
  number  = {55},
  pages   = {1--35},
  year    = {2017}
}

@inproceedings{niu2016ordinal,
  title     = {Ordinal Regression with Multiple Output {CNN} for Age Estimation},
  author    = {Niu, Zhenxing and Zhou, Mo and Wang, Le and Gao, Xinbo and Hua, Gang},
  booktitle = {Proceedings of the IEEE Conference on Computer Vision and Pattern Recognition (CVPR)},
  pages     = {4920--4928},
  year      = {2016}
}

@inproceedings{wang2023ord2seq,
  title     = {Ord2Seq: Regarding Ordinal Regression as Label Sequence Prediction},
  author    = {Wang, Jinhong and Cheng, Yi and Chen, Jintai and Chen, TingTing and Chen, Danny and Wu, Jian},
  booktitle = {Proceedings of the IEEE/CVF International Conference on Computer Vision (ICCV)},
  pages     = {5865--5875},
  year      = {2023}
}

@inproceedings{he2022rethinking,
  title     = {Rethinking Image Aesthetics Assessment: Models, Datasets and Benchmarks},
  author    = {He, Shuai and Zhang, Yongchang and Xie, Rui and Jiang, Dongxiang and Ming, Anlong},
  booktitle = {International Joint Conference on Artificial Intelligence (IJCAI)},
  pages     = {942--948},
  year      = {2022}
}

@inproceedings{yu2024clip,
  title     = {{CLIP-DR}: Textual Knowledge-Guided Diabetic Retinopathy Grading with Ranking-Aware Prompting},
  author    = {Yu, Qinkai and Xie, Jianyang and Nguyen, Anh and Zhao, He and Zhang, Jiong and Fu, Huazhu and Zhao, Yitian and Zheng, Yalin and Meng, Yanda},
  booktitle = {International Conference on Medical Image Computing and Computer-Assisted Intervention (MICCAI)},
  pages     = {667--677},
  year      = {2024}
}

@inproceedings{cheng2023robust,
  title     = {Robust Image Ordinal Regression with Controllable Image Generation},
  author    = {Cheng, Yi and Ying, Haochao and Hu, Renjun and Wang, Jinhong and Zheng, Wenhao and Zhang, Xiao and Chen, Danny and Wu, Jian},
  booktitle = {Proceedings of the Thirty-Second International Joint Conference on Artificial Intelligence ({IJCAI}-23)},
  pages     = {627--635},
  year      = {2023},
  publisher = {International Joint Conferences on Artificial Intelligence Organization},
  doi       = {10.24963/ijcai.2023/70}
}

@article{albuquerque2021ordinal,
  title   = {Ordinal Losses for Classification of Cervical Cancer Risk},
  author  = {Albuquerque, Tom{\'e} and Cruz, Ricardo and Cardoso, Jaime S.},
  journal = {PeerJ Computer Science},
  volume  = {7},
  pages   = {e457},
  year    = {2021}
}

@article{zhang2024new,
  title   = {A New Benchmark: Clinical Uncertainty and Severity Aware Labeled Chest {X}-Ray Images with Multi-Relationship Graph Learning},
  author  = {Zhang, Mengliang and Hu, Xinyue and Gu, Lin and Liu, Liangchen and Kobayashi, Kazuma and Harada, Tatsuya and Yan, Yan and Summers, Ronald M. and Zhu, Yingying},
  journal = {IEEE Transactions on Medical Imaging},
  volume  = {44},
  number  = {1},
  pages   = {338--347},
  year    = {2025},
  doi     = {10.1109/TMI.2024.3441494}
}

@article{kwon1997ordinal,
  title   = {Ordinal Pairwise Partitioning ({OPP}) Approach to Neural Networks Training in Bond Rating},
  author  = {Kwon, Young S. and Han, Ingoo and Lee, Kun Chang},
  journal = {International Journal of Intelligent Systems in Accounting, Finance and Management},
  volume  = {6},
  number  = {1},
  pages   = {23--40},
  year    = {1997}
}

@article{fernandez2013addressing,
  title   = {Addressing the {EU} Sovereign Ratings Using an Ordinal Regression Approach},
  author  = {Fern{\'a}ndez-Navarro, Francisco and Campoy-Mu{\~n}oz, Pilar and de la Paz-Mar{\'i}n, M{\'o}nica and Herv{\'a}s-Mart{\'i}nez, C{\'e}sar and Yao, Xin},
  journal = {IEEE Transactions on Cybernetics},
  volume  = {43},
  number  = {6},
  pages   = {2228--2240},
  year    = {2013},
  doi     = {10.1109/TSMCC.2013.2247595}
}

@inproceedings{vovk1999machine,
  title     = {Machine-Learning Applications of Algorithmic Randomness},
  author    = {Vovk, Volodya and Gammerman, Alexander and Saunders, Craig},
  booktitle = {Proceedings of the Sixteenth International Conference on Machine Learning (ICML)},
  year      = {1999}
}

@article{lei2018distribution,
  title   = {Distribution-Free Predictive Inference for Regression},
  author  = {Lei, Jing and G'Sell, Max and Rinaldo, Alessandro and Tibshirani, Ryan J. and Wasserman, Larry},
  journal = {Journal of the American Statistical Association},
  volume  = {113},
  number  = {523},
  pages   = {1094--1111},
  year    = {2018}
}

@article{oliveira2024split,
  title   = {Split Conformal Prediction and Non-Exchangeable Data},
  author  = {Oliveira, Roberto I. and Orenstein, Paulo and Ramos, Thiago and Romano, Joao Vitor},
  journal = {Journal of Machine Learning Research},
  volume  = {25},
  number  = {225},
  pages   = {1--38},
  year    = {2024}
}

@inproceedings{huang2024labelrank,
  title     = {Conformal Prediction for Deep Classifier via Label Ranking},
  author    = {Huang, Jianguo and Xi, Huajun and Zhang, Linjun and Yao, Huaxiu and Qiu, Yue and Wei, Hongxin},
  booktitle = {International Conference on Machine Learning (ICML)},
  year      = {2024}
}

@misc{huang2025conformal,
  title        = {Conformal Prediction for Deep Classifier via Truncating},
  author       = {Huang, Jianguo and Cai, Xinyu and Liu, Kangdao and Cao, Yuzhou and Wei, Hongxin and An, Bo},
  year         = {2025},
  howpublished = {OpenReview},
  note         = {{NeurIPS} 2025 poster},
  url          = {https://openreview.net/forum?id=uUkpYafkVl}
}

@inproceedings{ding2024class,
  title     = {Class-Conditional Conformal Prediction with Many Classes},
  author    = {Ding, Tiffany and Angelopoulos, Anastasios N. and Bates, Stephen and Jordan, Michael I. and Tibshirani, Ryan J.},
  booktitle = {Advances in Neural Information Processing Systems},
  volume    = {36},
  pages     = {64555--64576},
  year      = {2023}
}

@inproceedings{shi2024conformal,
  title     = {Conformal Prediction for Class-wise Coverage via Augmented Label Rank Calibration},
  author    = {Shi, Yuanjie and Ghosh, Subhankar and Belkhouja, Taha and Doppa, Jana and Yan, Yan},
  booktitle = {Advances in Neural Information Processing Systems (NeurIPS)},
  year      = {2024}
}

@inproceedings{vovk2012conditional,
  title     = {Conditional Validity of Inductive Conformal Predictors},
  author    = {Vovk, Vladimir},
  booktitle = {Asian Conference on Machine Learning (ACML)},
  pages     = {475--490},
  year      = {2012}
}

@inproceedings{feldman2021improving,
  title     = {Improving Conditional Coverage via Orthogonal Quantile Regression},
  author    = {Feldman, Shai and Bates, Stephen and Romano, Yaniv},
  booktitle = {Advances in Neural Information Processing Systems},
  volume    = {34},
  pages     = {2060--2071},
  year      = {2021}
}

@article{gibbs2023conformal,
  title   = {Conformal Prediction with Conditional Guarantees},
  author  = {Gibbs, Isaac and Cherian, John J. and Cand{\`e}s, Emmanuel J.},
  journal = {Journal of the Royal Statistical Society Series B: Statistical Methodology},
  volume  = {87},
  number  = {4},
  pages   = {1100--1126},
  year    = {2025},
  doi     = {10.1093/jrsssb/qkaf008}
}

@inproceedings{gao2025volume,
  title     = {Volume Optimality in Conformal Prediction with Structured Prediction Sets},
  author    = {Gao, Chao and Shan, Liren and Srinivas, Vaidehi and Vijayaraghavan, Aravindan},
  booktitle = {Proceedings of the 42nd International Conference on Machine Learning},
  pages     = {18495--18527},
  year      = {2025},
  volume    = {267},
  series    = {Proceedings of Machine Learning Research},
  publisher = {PMLR}
}

@inproceedings{cresswell2024human,
  title     = {Conformal Prediction Sets Improve Human Decision Making},
  author    = {Cresswell, Jesse C. and Sui, Yi and Kumar, Bhargava and Vouitsis, No{\"e}l},
  booktitle = {Proceedings of the 41st International Conference on Machine Learning},
  pages     = {9439--9457},
  year      = {2024},
  volume    = {235},
  series    = {Proceedings of Machine Learning Research},
  publisher = {PMLR}
}

@inproceedings{zhang2024utility,
  title     = {Evaluating the Utility of Conformal Prediction Sets for {AI}-Advised Image Labeling},
  author    = {Zhang, Dongping and Chatzimparmpas, Angelos and Kamali, Negar and Hullman, Jessica},
  booktitle = {Proceedings of the 2024 CHI Conference on Human Factors in Computing Systems},
  year      = {2024},
  doi       = {10.1145/3613904.3642446}
}

@inproceedings{babbar2022utility,
  title     = {On the Utility of Prediction Sets in Human-{AI} Teams},
  author    = {Babbar, Varun and Bhatt, Umang and Weller, Adrian},
  booktitle = {Proceedings of the Thirty-First International Joint Conference on Artificial Intelligence},
  pages     = {2457--2463},
  year      = {2022},
  doi       = {10.24963/ijcai.2022/341}
}

@article{zhang2024structured,
  title   = {Conformal Structured Prediction},
  author  = {Zhang, Botong and Li, Shuo and Bastani, Osbert},
  journal = {arXiv preprint arXiv:2410.06296},
  year    = {2024}
}

\onecolumn
\appendix
\clearpage

\section{Proofs}
\label{app:proofs}

Throughout the proofs, fix an input $x$ and abbreviate
$v_\ell=V_M(x,\ell)$ and $R_\ell=R_{M,\ell}(x)$. The optimal values are
non-decreasing, with $v_0=0$. Whenever $v_\ell=v_{\ell-1}$, the tie rule
reuses the preceding region.

\begin{proof}[Proof of Theorem~\ref{thm:dp}]
We prove the two recurrences by induction over the prefix length $k$.

Consider a region counted by $E_{k,m,\ell}$. It contains label $k$. If it also
contains label $k-1$, removing $k$ leaves a feasible region counted by
$E_{k-1,m,\ell-1}$. If it omits label $k-1$, then $k$ starts a new interval.
Removing $k$ leaves a feasible region on the prefix $[k-2]$ with at most
$m-1$ intervals and at most $\ell-1$ selected labels, which is counted by
$F_{k-2,m-1,\ell-1}$. Conversely, adding $k$ to any feasible predecessor in the first case extends
the final interval, while adding $k$ to any feasible predecessor in the second
case starts one new interval. Thus the two cases are exhaustive and give
Equation~\eqref{eq:dp-end}.

A region counted by $F_{k,m,\ell}$ either omits label $k$, in which case it is
counted by $F_{k-1,m,\ell}$, or contains label $k$, in which case it is counted
by $E_{k,m,\ell}$. Conversely, every region from either predecessor is feasible
for $F_{k,m,\ell}$. This gives Equation~\eqref{eq:dp-prefix}.

The boundary conventions represent the empty region and exclude infeasible
states. Therefore $F_{K,M,\ell}$ maximizes predicted probability over exactly
the feasible family in Equation~\eqref{eq:length-indexed}, so it equals
$V_M(x,\ell)$. Stored predecessor choices recover $R_{M,\ell}(x)$. Plateau
inheritance implements the stated deterministic convention.

The displayed table has $O(K^2M)$ states and each update uses a constant
number of preceding states. The mode-constrained version duplicates the table
according to whether the mode has already been selected, which changes only
the constant factor. Equation~\eqref{eq:target-region} then selects the
smallest length budget whose optimal value reaches $\tau$, so its output is an
exact pointwise minimum-length region. At $M{=}1$, one target can instead be
solved in $O(K)$ by the min-CPS sliding-window algorithm.
\end{proof}

\begin{proof}[Proof of Proposition~\ref{prop:nonnested}]
Take
\[
\begin{aligned}
K&=6, \qquad M=2,\\
p&=(0.15,0.25,0.01,0.20,0.10,0.29).
\end{aligned}
\]
Exhaustive enumeration gives the unique optimal regions
\begin{align*}
R_{M,1}(x)&=\{6\}, & R_{M,2}(x)&=\{2,6\},\\
R_{M,3}(x)&=\{1,2,6\}, & R_{M,4}(x)&=\{2,4,5,6\},\\
R_{M,5}(x)&=\{1,2,4,5,6\}.
\end{align*}
Their predicted probabilities are $0.29$, $0.54$, $0.69$, $0.84$, and
$0.99$. In particular,
$R_{M,3}(x)\not\subseteq R_{M,4}(x)$ because label $1$ belongs to the former
but not the latter. Both regions are unique. Since the optimal value strictly
increases at both length budgets, suitable targets $\tau_1<\tau_2$ make
Equation~\eqref{eq:target-region} return these two regions.
\end{proof}

\begin{lemma}[Target-region containment]
\label{lem:entry}
Fix $x$ and $\tau\in(0,1]$, and let
\[
r=\min\{\ell\in[K]:V_M(x,\ell)\ge\tau\}.
\]
For every $q\ge\tau$,
\[
R_{M,r}(x)\subseteq C_M^q(x).
\]
\end{lemma}

\begin{proof}
Take any $y\in R_{M,r}(x)$. Let $\ell_y\le r$ be the first length budget whose
selected region contains $y$. By Equation~\eqref{eq:score},
\[
\score_M(x,y)=v_{\ell_y-1}\le v_{r-1}<\tau\le q,
\]
where the strict inequality follows from the minimality of $r$. Therefore
$y\in C_M^q(x)$.
\end{proof}

\begin{proof}[Proof of Theorem~\ref{thm:coverage}]
After conditioning as stated in the theorem, the score map $\score_M$ is
fixed before final calibration. Thus the calibration scores
$\score_M(X_i,Y_i)$ and the test score
$\score_M(X,Y)$ are exchangeable. The standard split-conformal order-statistic
argument gives
\[
\mathbb P\{\score_M(X,Y)\le\qhat\}\ge1-\alpha.
\]
The event inside the probability is exactly
$Y\in C_M^{\qhat}(X)$, which proves the lower bound. If all $n+1$ scores are
almost surely distinct, the rank of the test score is uniform and the upper
bound is $1-\alpha+1/(n+1)$.
\end{proof}

\begin{proof}[Proof of Proposition~\ref{prop:reduction}]
At $M{=}1$ with the mode constraint, the feasible regions in
Equation~\eqref{eq:pointwise} are intervals containing $\hat m(x)$. This is
exactly the min-CPS pointwise optimization. Equation~\eqref{eq:target-region}
recovers its minimum-length solution from the length-indexed values. Hence the optimal
lengths agree. Identical choices among tied minimizers give the same
interval path and hence the same entry scores. With the same calibration data,
quantile, and threshold inclusion rule, the resulting predictors agree.
\end{proof}

\begin{proof}[Proof of Proposition~\ref{prop:projection}]
Let $C$ have $c>M$ maximal intervals separated by $c-1$ interior gaps. Any
superset with at most $M$ intervals must completely fill at least $c-M$ of
these gaps. Filling the $c-M$ shortest gaps minimizes the number of added
labels. If a proposed solution fills a longer gap while leaving a shorter one
unfilled, swapping them preserves the interval count and cannot increase
cardinality. This proves the minimal-superset claim. When $c\le M$, the
identity projection is already optimal.
\end{proof}

\begin{proof}[Proof of Theorem~\ref{thm:deployed}]
By definition, $\widehat C_M(x)=\Pi_M(C_M^{\qhat}(x))$ contains
$C_M^{\qhat}(x)$. Therefore every covered label remains covered and
Theorem~\ref{thm:coverage} gives the marginal coverage lower bound. The
projection stops only after at most $M$ intervals remain, which gives the
pointwise budget.
\end{proof}

\begin{proposition}[Price of the interval budget]
\label{prop:price}
Consider the unconstrained pointwise problem. Fix $x$ and $\tau$. Let
$B_\infty$ be a minimum-cardinality subset of $[K]$ whose predicted
probability is at least $\tau$. Let
\[
r=\min\{\ell\in[K]:V_M(x,\ell)\ge\tau\}
\quad\text{and}\quad
B_M=R_{M,r}(x).
\]
Suppose $B_\infty$ has $c$ intervals whose
interior gap lengths are $g_1\le\cdots\le g_{c-1}$. Then
\[
|B_\infty|
\le |B_M|
\le |B_\infty|
+\sum_{i=1}^{(c-M)_+}g_i,
\]
where $(a)_+=\max\{a,0\}$ and an empty sum is zero.
\end{proposition}

\begin{proof}
The lower bound holds because every set with at most $M$ intervals is also an
arbitrary subset of $[K]$. For the upper bound, apply $\Pi_M$ to $B_\infty$.
The projected set contains $B_\infty$, so its predicted probability remains at
least $\tau$, and it has at most $M$ intervals. It is therefore feasible for
the target rule in Equation~\eqref{eq:target-region}.
Proposition~\ref{prop:projection} shows that the projection adds exactly the
labels in the $(c-M)_+$ shortest gaps. The minimum-length $M$-interval output
cannot be larger than this feasible projection.
\end{proof}

\section{Implementation}
\label{app:impl}

\paragraph{Dynamic-program boundaries.}
For nonnegative budgets, set $F_{r,m,\ell}=0$ whenever $r\le0$, and set
$F_{k,m,0}=F_{k,0,\ell}=0$. A state with a negative budget has value
$-\infty$, and $E_{k,m,\ell}=-\infty$ when $k\le0$, $m=0$, or $\ell=0$.
These conventions represent the empty region and allow the first selected
interval to start at any ordinal label. Stored predecessor choices recover the
selected labels after the last update.

\paragraph{Deterministic tie-breaking.}
We record the fixed order used by the implementation when several transitions
have the same value. Dynamic-program values are compared with tolerance
$\varepsilon=10^{-12}$. A candidate replaces the current value only when it
is larger by more than $\varepsilon$. In the ending state
$E_{k,m,\ell}$, extending the interval from $k-1$ is checked before starting a
new interval at $k$. In the prefix state $F_{k,m,\ell}$, omitting label $k$ is
checked before selecting it. To recover $R_{M,\ell}(x)$ after a strict increase
in $V_M(x,\ell)$, the implementation checks realized cardinality in increasing
order and then interval count in increasing order. If $V_M(x,\ell)$ equals
$V_M(x,\ell-1)$ within tolerance, it reuses $R_{M,\ell-1}(x)$.

For the mode-constrained ablation, the implementation maintains two copies of
each state according to whether $\hat m(x)$ has already been selected. A
terminal state is feasible only in the selected copy. This additional state
does not change the $O(K^2M)$ time or space order. Any fixed
calibration-independent ordering makes the minimum inclusion level well
defined and is sufficient for Theorem~\ref{thm:coverage}.

\paragraph{Numerical tolerance.}
All exactness statements are for exact arithmetic. The implementation treats
objective differences within $10^{-12}$ as ties. This may change the selected
representative and its label membership. Objective values agree only up to
that tolerance.

\begin{figure}[htbp]
\centering
\includegraphics[width=.47\columnwidth]{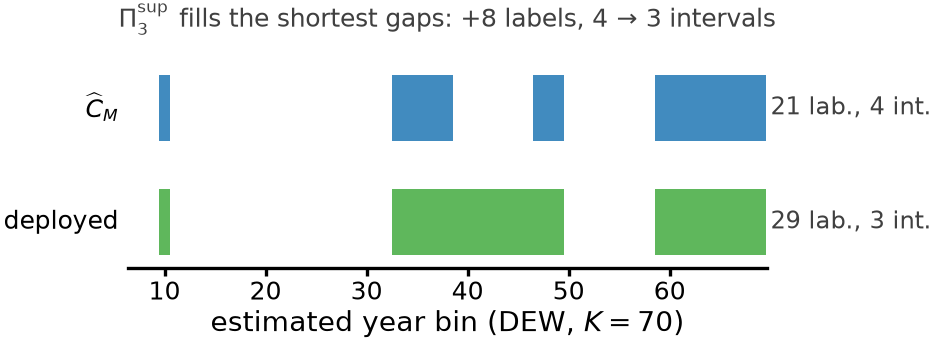}
\caption{The shortest-gap projection of Section~\ref{sec:projection} on one
real DEW input at $M{=}3$. The calibrated score set $C_M^{\qhat}$
has four intervals, one more than the budget, because it combines labels that
first appeared in different pointwise optima. Filling the single shortest gap
yields the minimum-cardinality superset with three intervals
(Proposition~\ref{prop:projection}) at a cost of eight labels on this input.
Across the six datasets, projection increased mean size by at most $0.11\%$ (Appendix Table~\ref{tab:projection}). This input is chosen to show the
projection acting: on most inputs $C_M^{\qhat}$ already meets the budget and the
projection is the identity.}
\label{fig:projection}
\end{figure}

\paragraph{The unrestricted endpoint.}
Without an interval budget, Equation~\eqref{eq:length-indexed} selects the
labels with the largest predicted probabilities. Equation~\eqref{eq:target-region}
therefore returns the smallest set formed by the most probable labels. Its
total predicted probability reaches $\tau$. Its cutoff is induced by $\tau$ and the
per-input probability ordering, not by an external global threshold. It
differs from marginal OPS, which thresholds a globally calibrated probability.
The contribution of this paper is therefore the finite-$M$ ordinal constraint
with exact optimization, not density thresholding.

\begin{figure}[htbp]
\centering
\includegraphics[width=0.94\linewidth]{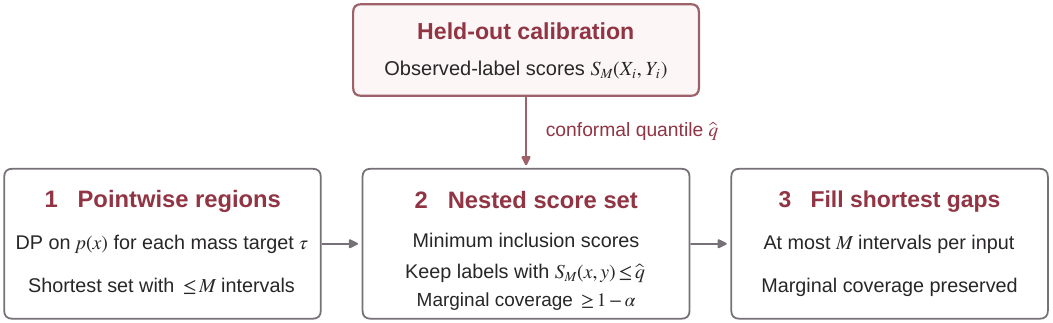}
\caption{The three stages of LMO-CPS. Under exchangeability, thresholding scores at the held-out calibration quantile $\widehat q$ gives marginal coverage of at least $1-\alpha$.}
\label{fig:lmo-pipeline}
\end{figure}
\FloatBarrier

\section{Penalized Form}
\label{app:penalty}

For fixed $\lambda\ge0$, the unconstrained penalized objective
\[
J_{M,\lambda}(x)=\max_{B\in\family_M}
\bigl\{\predprob_x(B)-\lambda|B|\bigr\}
\]
is solvable in $O(KM)$ by replacing the selected-label reward $p_y(x)$ with
$p_y(x)-\lambda$ in a DP that tracks only position, interval count and
open/closed state. For the mode-constrained variant, the skip transition
at $k=\hat m(x)$ is disallowed. It is a useful companion
when one operating point suffices, but it is not equivalent to the
constraint form for every target predicted probability.

\begin{proposition}[Envelope characterization]
\label{prop:envelope}
Fix $x$ and write $P_\ell=V_M(x,\ell)$. Then
\[
J_{M,\lambda}(x)=V(\lambda)
=\max_{0\le\ell\le K}(P_\ell-\lambda\ell).
\]
The value $V$ is convex, non-increasing and piecewise linear in $\lambda$.
Under the fixed smallest-length tie convention, an optimizer
$\ell^{\star}(\lambda)$ is non-increasing. A length is exposed by some
$\lambda\ge0$ exactly when $(\ell,P_\ell)$ lies on the upper concave hull of
$\{(j,P_j)\}_{j=0}^K$ (including collinear hull points). Consecutive hull
vertices $\ell<\ell'$ exchange optimality at
$\lambda=(P_{\ell'}-P_\ell)/(\ell'-\ell)$. Hence varying $\lambda$ exposes
only hull lengths. A target $\tau$ whose shortest feasible length
$\min\{\ell:P_\ell\ge\tau\}$ lies strictly below that hull is unreachable by
any penalty.
\end{proposition}

\begin{proof}
Let $P_M^{=}(x,j)=\max_{B\in\family_M,|B|=j}\predprob_x(B)$, with value
$-\infty$ if no such set exists. Partitioning by realized cardinality gives
\[
J_{M,\lambda}(x)=\max_j\{P_M^{=}(x,j)-\lambda j\}.
\]
Also $P_\ell=\max_{j\le\ell}P_M^{=}(x,j)$. For every $\ell$, if $j\le\ell$
attains $P_\ell$, then $P_\ell-\lambda\ell\le
P_M^{=}(x,j)-\lambda j$, conversely, for every $j$,
$P_j-\lambda j\ge P_M^{=}(x,j)-\lambda j$. Maximizing proves the value
identity. The remaining claims are the standard upper-envelope geometry of
the affine functions $P_\ell-\lambda\ell$: their pointwise maximum is
convex, non-increasing and piecewise linear, and exposed lines correspond to
points on the upper concave hull. The monotonicity of the smallest maximizing
length follows from increasing the nonnegative price per selected label.
\end{proof}

\paragraph{Exact-length recovery.}
The equality above is at the value level. To recover a penalized set, retain
the DP backpointer for the exposed realized length. At a fixed length budget
$\ell$, subtracting $\lambda\ell$ from $P_\ell$ can overcharge an optimizer
that actually uses fewer than $\ell$ labels. This is why the implementation
charges $\lambda$ on each selected-label transition rather than after the
fact. More importantly, the penalized formulation omits lengths below the upper hull,
whereas the score in Section~\ref{sec:score} needs every length and therefore
the full $O(K^2M)$ set of length-indexed values.

\paragraph{Optional interval-count penalty.}
One may further study
$\max_B\{\predprob_x(B)-\lambda|B|-\eta(\kappa(B)-1)_+\}$ by charging $\eta$
when a new interval beyond the first is opened, at unchanged $O(KM)$
complexity. This optional trade-off is not part of LMO-CPS or any reported
claim in this paper.

\section{Additional Setup}
\label{app:expsetup}

\paragraph{Multimodality stratification.}
Take the strict local maxima of the sequence $p_1(x),\ldots,p_K(x)$, discarding any peak whose
height above its deepest flanking valley is below
\[
\varrho=\min\{0.03,\max\{2/K,0.005\}\}.
\]
The $2/K$ floor prevents
floating-point ripple from manufacturing spurious modes at $K\approx100$.
Let the two highest surviving peaks be $\pi_1,\pi_2$ with heights
$h_1\ge h_2$, separation $\delta=|\pi_1-\pi_2|$ and interior valley
$v=\min_{\pi_1<y<\pi_2}p_y(x)$. An input is \emph{strongly multimodal} iff it
has at least two surviving modes and $\delta\ge\delta_0$, $h_2\ge h_0$ and
$1-v/h_2\ge d_0$. It is \emph{weakly multimodal} if it has at least two
modes but some threshold fails, and \emph{unimodal} otherwise. The thresholds
$(\delta_0,h_0,d_0)=(2,0.15,0.5)$ and the label-free stratum are fixed a
priori.

\paragraph{Selection frequencies.}
$N{=}4$ candidate budgets, $10$ trials. For the four min-CPS benchmarks the
released softmax vectors are the inputs $p(x)$ and we reuse the released
permutation files, using the first $10{,}950$ rows for IMDB-WIKI. DEW and
Flight Price use ten fixed seeds. On each trial $M$ is selected on an internal
calibration/evaluation split of $\Dtune$ by the rule
$M^\star=\min\{M:\widehat L_M\le1.01\min_m\widehat L_m\}$, where
$\widehat L_M$ is mean projected set size at inner-split coverage
$1-\alpha$. The sets $\Dcal$ and $\Dtest$ are not used for selection.

\begin{table}[htbp]
\centering\footnotesize
\setlength{\tabcolsep}{4pt}
\begin{tabular}{@{}lcccc@{}}
\toprule
Dataset & $\Pr(M^{\star}{=}1)$ & $\Pr(M^{\star}{=}2)$ & $\Pr(M^{\star}{=}3)$ & $\Pr(M^{\star}{=}4)$ \\
\midrule
Avocado Price & $0.0$ & $0.0$ & $0.0$ & $1.0$ \\
Flight Price  & $0.0$ & $0.2$ & $0.8$ & $0.0$ \\
DEW           & $0.0$ & $0.2$ & $0.8$ & $0.0$ \\
UTKFace       & $0.9$ & $0.0$ & $0.1$ & $0.0$ \\
Temperature   & $1.0$ & $0.0$ & $0.0$ & $0.0$ \\
IMDB-WIKI     & $0.7$ & $0.2$ & $0.1$ & $0.0$ \\
\bottomrule
\end{tabular}
\caption{Per-trial frequency of the selected interval budget $M^{\star}$ over
$10$ trials (held-out selection on $\Dtune$). Selection returns to a single
interval in most trials on the three datasets with little multimodality and
does not select $M^{\star}{=}1$ on the three with substantial multimodality.}
\label{tab:selfreq}
\end{table}

\begin{table}[htbp]
\centering
\footnotesize
\setlength{\tabcolsep}{4pt}
\begin{tabular}{@{}lrrr@{}}
\toprule
Dataset & Unimodal & Weak MM & Strong MM ($\rho_{\mathrm{mm}}$) \\
\midrule
Avocado      &  $0.4\%$ & $17.0\%$ & $\mathbf{82.6\%}$ \\
DEW          & $45.4\%$ & $25.6\%$ & $\mathbf{29.1\%}$ \\
Flight Price & $58.5\%$ & $23.6\%$ & $\mathbf{17.9\%}$ \\
UTKFace      &  $1.4\%$ & $90.9\%$ &  $7.7\%$ \\
Temperature  & $33.2\%$ & $61.1\%$ &  $5.7\%$ \\
IMDB-WIKI    & $\mathbf{100.0\%}$ &  $0.0\%$ &  $0.0\%$ \\
\bottomrule
\end{tabular}
\caption{Prevalence of multimodality in the predictive distributions,
computed from the predicted probability vector $p(x)$ alone. The regime LMO-CPS targets is common on
some datasets and entirely absent on others. IMDB-WIKI is unimodal for every
input. We therefore tune the budget separately on each dataset. Rows may not sum to $100\%$ because of rounding.}
\label{tab:strata}
\end{table}

\begin{table}[htbp]
\centering
\footnotesize
\setlength{\tabcolsep}{4pt}
\begin{tabular}{@{}lccc@{}}
\toprule
Dataset & $\qhat$ & Coverage & Avg.\ size (ours / published) \\
\midrule
Temperature & $0.6303$ & $0.9017 \pm 0.0045$ & $5.0904$ / $5.0902$ \\
UTKFace     & $0.8387$ & $0.9025 \pm 0.0054$ & $29.7576$ / $29.7669$ \\
Avocado     & $0.8765$ & $0.9035 \pm 0.0054$ & $9.1176$ / $9.1179$ \\
IMDB-WIKI   & $0.8190$ & $0.9023 \pm 0.0051$ & $28.1799$ / $28.1761$ \\
\bottomrule
\end{tabular}
\caption{Reproduction of min-CPS under its own protocol (released
permutations, $50/50$ split, $\alpha{=}0.1$, $10$ trials). Our port follows
the released code's expansion, tie-break and quantile conventions and
reproduces the published sizes to within $0.01$ labels. Residual differences
are at the $10^{-3}$-label level. Our re-runs of Ordinal APS, Naive CDF and
WCRC likewise match their published values to within $1\%$. Values in
Table~\ref{tab:main} differ because they use our four-way split rather than
the original $50/50$ protocol.}
\label{tab:repro}
\end{table}

\begin{table}[htbp]
\centering\footnotesize
\setlength{\tabcolsep}{4pt}
\begin{tabular}{@{}lccccc@{}}
\toprule
Dataset & $N$ & $K$ & $|\Dtune|$/$|\Dcal|$/$|\Dtest|$ & $n$ & $1/(n{+}1)$ \\
\midrule
Avocado Price & $10{,}950$ & $33$  & $3650/3650/3650$    & $3650$  & $2.7{\times}10^{-4}$ \\
Flight Price  & $53{,}488$ & $56$  & $17829/17829/17830$ & $17829$ & $5.6{\times}10^{-5}$ \\
DEW           & $20{,}000$ & $70$  & $6666/6666/6668$    & $6666$  & $1.5{\times}10^{-4}$ \\
IMDB-WIKI     & $10{,}950$ & $101$ & $3650/3650/3650$    & $3650$  & $2.7{\times}10^{-4}$ \\
Temperature   & $21{,}986$ & $107$ & $7328/7328/7330$    & $7328$  & $1.4{\times}10^{-4}$ \\
UTKFace       & $11{,}854$ & $111$ & $3951/3951/3952$    & $3951$  & $2.5{\times}10^{-4}$ \\
\bottomrule
\end{tabular}
\caption{Dataset statistics, discretization and split sizes. $\Dtune$,
$\Dcal$ and $\Dtest$ are equal thirds of the working set. Here $n{=}|\Dcal|$ and
$1/(n{+}1)$ is the conformal quantile resolution. Probability vectors are
released or precomputed: Avocado, UTKFace, IMDB-WIKI and Temperature use the
benchmark softmax outputs of the respective ordinal-CP references. DEW uses an
ImageNet-pretrained ResNet-50 fine-tuned to the $K$ date bins (top-1 $0.44$,
MAE $5.42$, ECE $0.32$). Flight Price uses a $100$-tree random forest on the
tabular features, whose \texttt{predict\_proba} gives the class scores (top-1
$0.79$, MAE $0.61$, ECE $0.03$). Its exact-zero bins are the source of the
support gaps LMO-CPS exploits. IMDB-WIKI uses the benchmark's $10{,}950$-row
working subsample of $85{,}926$.}
\label{tab:datasets}
\end{table}

\section{Additional Results}
\label{app:expresults}

\begin{table}[htbp]
\centering
\footnotesize
\setlength{\tabcolsep}{5pt}
\begin{tabular}{@{}lcccc@{}}
\toprule
& \multicolumn{2}{c}{Naive CDF} & \multicolumn{2}{c}{WCRC} \\
\cmidrule(lr){2-3}\cmidrule(l){4-5}
Dataset & Size & Coverage & Size & Coverage \\
\midrule
Avocado & $23.222$ & $.901$ & $15.199$ & $.904$ \\
Flight Price & $39.387$ & $.900$ & $1.927$ & $.899$ \\
DEW & $42.318$ & $.903$ & $20.772$ & $.901$ \\
UTKFace & $73.551$ & $.902$ & $32.076$ & $.904$ \\
Temperature & $41.189$ & $.899$ & $5.373$ & $.902$ \\
IMDB-WIKI & $37.702$ & $.900$ & $29.171$ & $.903$ \\
\bottomrule
\end{tabular}
\caption{Mean prediction-set size and coverage for Naive CDF and WCRC over the ten folds in Table~\ref{tab:main}.
Conditional OPI and OPS are not reported because they target a different coverage guarantee from the marginal comparison in the main paper.}
\label{tab:naivecdf}
\end{table}

\begin{table}[htbp]
\centering\footnotesize
\setlength{\tabcolsep}{3.5pt}
\begin{tabular}{@{}llccccc@{}}
\toprule
Dataset (modal $M^{\star}$) & Method & Cov. & mean $\kappa$ & p95 & max & $\kappa{>}M^{\star}$ \\
\midrule
Avocado ($4$)     & LMO-CPS & $.908$ & $3.42$ & $4$ & $4$ & $0.0\%$ \\
                  & OPS     & $.907$ & $3.60$ & $5$ & $5$ & - \\
\cmidrule(l){2-7}
Flight Price ($3$)& LMO-CPS & $.900$ & $1.25$ & $2.1$ & $3$ & $0.0\%$ \\
                  & OPS     & $.900$ & $1.25$ & $2$ & $5$ & - \\
\cmidrule(l){2-7}
DEW ($3$)         & LMO-CPS & $.903$ & $2.10$ & $2.8$ & $3$ & $0.0\%$ \\
                  & OPS     & $.901$ & $6.24$ & $14.0$ & $21$ & - \\
\cmidrule(l){2-7}
UTKFace ($1$)     & LMO-CPS & $.904$ & $1.16$ & $1.2$ & $3$ & $0.0\%$ \\
                  & OPS     & $.903$ & $7.22$ & $17.1$ & $28$ & - \\
\cmidrule(l){2-7}
Temperature ($1$) & LMO-CPS & $.900$ & $1.00$ & $1$ & $1$ & $0.0\%$ \\
                  & OPS     & $.900$ & $2.23$ & $6$ & $9$ & - \\
\cmidrule(l){2-7}
IMDB-WIKI ($1$)   & LMO-CPS & $.904$ & $1.01$ & $1.0$ & $3$ & $0.0\%$ \\
                  & OPS     & $.904$ & $1.01$ & $1.0$ & $4$ & - \\
\bottomrule
\end{tabular}
\caption{Interval counts over ten folds at $\alpha=0.1$. The p95 column averages the within-fold 95th percentiles. The maximum is taken over all test predictions. LMO-CPS never exceeded the budget selected for its fold. OPS has no interval budget.}
\label{tab:kappatails}
\end{table}

\begin{table}[htbp]
\centering
\footnotesize
\setlength{\tabcolsep}{4pt}
\begin{tabular}{@{}llccccc@{}}
\toprule
Dataset & $M^\star$ (folds) & $C_M^{\qhat}$ size / int. & deployed & one interval & $\kappa{>}M^\star$ & max added \\
\midrule
Avocado & $4{\times}10$ & $6.847$ / $3.42$ & $6.847$ & $9.452$ & $0.00\%$ & $0$ \\
Flight Price & $3{\times}8, 2{\times}2$ & $1.596$ / $1.25$ & $1.597$ & $2.439$ & $0.05\%$ & $8$ \\
DEW & $3{\times}8, 2{\times}2$ & $18.900$ / $2.10$ & $18.920$ & $26.254$ & $0.57\%$ & $14$ \\
UTKFace & $3{\times}1, 1{\times}9$ & $29.684$ / $1.17$ & $29.689$ & $30.195$ & $0.29\%$ & $7$ \\
Temperature & $1{\times}10$ & $5.225$ / $1.00$ & $5.225$ & $5.225$ & $0.00\%$ & $0$ \\
IMDB-WIKI & $3{\times}1, 2{\times}2, 1{\times}7$ & $29.107$ / $1.01$ & $29.107$ & $29.154$ & $0.0027\%$ & $12$ \\
\bottomrule
\end{tabular}
\caption{Shortest-gap projection with each fold's selected budget. The budget column lists the number of folds at each budget ($3{\times}8$ means $M^\star=3$ in eight folds). The last two columns give the fraction of raw sets over budget and the maximum number of labels added to a single set. Projection increased mean size by at most $0.11\%$ across the six datasets. Forcing one interval raised mean size by $38\%$--$53\%$ on Avocado, Flight Price, and DEW and by less than $1.73\%$ elsewhere. On IMDB-WIKI, one of $36{,}500$ test predictions required projection.}
\label{tab:projection}
\end{table}

\begin{table}[htbp]
\centering
\footnotesize
\setlength{\tabcolsep}{4pt}
\begin{tabular}{@{}lrrrr@{}}
\toprule
Dataset & $K$ & $M{=}2$ & $M{=}3$ & $\mu\mathrm{s}/K^2$ \\
\midrule
Avocado      &  $33$ & $21.5$  & $29.3$  & $19.7$ \\
Flight Price &  $56$ & $62.2$  & $82.7$  & $19.8$ \\
DEW          &  $70$ & $98.5$  & $130.0$ & $20.1$ \\
IMDB-WIKI    & $101$ & $197.9$ & $271.1$ & $19.4$ \\
Temperature  & $107$ & $226.1$ & $303.9$ & $19.7$ \\
UTKFace      & $111$ & $239.8$ & $327.8$ & $19.5$ \\
\bottomrule
\end{tabular}
\caption{Per-input dynamic-program cost in milliseconds on a single CPU
core, and cost normalized by $K^2$ at $M{=}2$. The normalized column is flat
to within $\pm2\%$ over an $11\times$ range of $K^2$, confirming the
$O(K^2M)$ complexity of Theorem~\ref{thm:dp}. The dynamic program runs once
per input and yields the optimal set at \emph{every} target predicted probability $\tau$.
These are absolute per-input measurements on a single core. We do not amortize
across targets or compare against baseline wall-clock, which depends on
unrelated implementation details.}
\label{tab:runtime}
\end{table}

\begin{table}[htbp]
\centering\footnotesize
\setlength{\tabcolsep}{4pt}
\begin{tabular}{@{}lccccc@{}}
\toprule
 & \multicolumn{2}{c}{$M{=}1$} & \multicolumn{3}{c}{unconstrained} \\
\cmidrule(lr){2-3}\cmidrule(l){4-6}
Dataset & $\hat m\in B$ & free & $M{=}1$ & $M{=}2$ & $M{=}3$ \\
\midrule
Avocado Price & $9.161$  & $9.161$  & $9.161$  & $8.234$  & $7.384$ \\
Flight Price  & $1.891$  & $1.896$  & $1.896$  & $1.623$  & $1.587$ \\
DEW           & $20.118$ & $20.105$ & $20.105$ & $19.137$ & $18.882$ \\
UTKFace       & $29.586$ & $29.575$ & $29.575$ & $30.008$ & $30.075$ \\
Temperature   & $5.225$  & $5.245$  & $5.245$  & $5.467$  & $5.568$ \\
IMDB-WIKI     & $29.158$ & $29.159$ & $29.159$ & $29.009$ & $29.017$ \\
\bottomrule
\end{tabular}
\caption{Mode-constraint attribution (E1): mean deployed set size for the
mode-constrained ($\hat m(x)\in B$) and unconstrained pointwise problems, each
cell calibrating its own $\qhat$ on the identical $\Dcal$ and deploying at its
own budget over the same $10$ folds. \emph{Mode-requirement effect} (columns
$\hat m\in B$ vs.\ free at $M{=}1$): removing the mode requirement moves the set
size by at most $0.4\%$ on every dataset, with mixed sign, because the shortest
single covering interval already contains the mode. At $M\ge2$ the two problems
return identical sizes (so only the unconstrained columns are shown).
\emph{Interval-budget effect} (unconstrained $M{=}1$ vs.\ $M{=}3$):
with a separate $\qhat$ for each budget, mean size falls on Avocado, Flight Price, and DEW,
rises on Temperature and UTKFace, and falls slightly on IMDB-WIKI.}
\label{tab:ablation}
\end{table}

\paragraph{Budget selection and baseline comparisons.}
On Temperature, increasing $M$ from 1 to 2 raised mean tuning size from $5.258$ to $5.490$ ($4.4\%$). Separately calibrated test means were $5.225$ and $5.467$ (Table~\ref{tab:ablation}). Table~\ref{tab:naivecdf} gives mean size and coverage for Naive CDF and WCRC. WCRC and Ordinal APS differed by at most $0.02$ labels on five of six datasets. Mean sizes for min-RCPS and min-CPS were within $0.3\%$ on Flight Price and IMDB-WIKI.

\paragraph{DP and classifier timing.}
Table~\ref{tab:runtime} reports single-core DP times at fixed budgets. In a separate comparison, we timed the DP solver on $300$ inputs per budget, excluding scoring and projection, and weighted $M{=}2$ and $M{=}3$ by their selection frequencies ($2/10$ and $8/10$ on both datasets). DP and classifier inference were timed on the same core within each dataset. They took $176.4$ and $124.4$\,ms per input on DEW (ResNet-50) and $146.0$ and $10.9$\,ms on Flight Price (random forest). The DP accounted for $58.6\%$ and $93.0\%$ of the respective totals.

\begin{table}[htbp]
\centering
\footnotesize
\setlength{\tabcolsep}{5pt}

\begin{tabular}{@{}lcc lcc@{}}
\toprule
& \multicolumn{2}{c}{vs.\ min-CPS} & \multicolumn{3}{c}{vs.\ best legacy baseline} \\
\cmidrule(lr){2-3}\cmidrule(l){4-6}
Dataset & Raw $p$ & Adjusted $p$ & Baseline & Raw $p$ & Adjusted $p$ \\
\midrule
Avocado Price & $9.90\times10^{-16}$ & $1.09\times10^{-14}$ & WCRC & $1.62\times10^{-18}$ & $1.95\times10^{-17}$ \\
Flight Price & $4.55\times10^{-11}$ & $4.55\times10^{-10}$ & WCRC & $1.65\times10^{-10}$ & $1.48\times10^{-9}$ \\
DEW & $3.94\times10^{-7}$ & $1.18\times10^{-6}$ & Ordinal APS & $2.58\times10^{-8}$ & $1.62\times10^{-7}$ \\
UTKFace & $0.760$ & $0.760$ & WCRC & $1.08\times10^{-8}$ & $8.64\times10^{-8}$ \\
Temperature & $2.32\times10^{-8}$ & $1.62\times10^{-7}$ & Ordinal APS & $3.20\times10^{-8}$ & $1.62\times10^{-7}$ \\
IMDB-WIKI & $5.02\times10^{-8}$ & $2.01\times10^{-7}$ & WCRC & $0.0835$ & $0.167$ \\
\bottomrule
\end{tabular}
\caption{Two-sided paired $t$-tests on fold-level mean prediction-set sizes for the ten folds in Table~\ref{tab:main} at a 90\% coverage target. LMO-CPS uses the budget chosen on each fold. On each dataset, we compare Naive CDF, Ordinal APS, and WCRC and select the method with the smallest mean set size at empirical coverage of at least $0.89$. We applied the Holm correction across all 12 tests and give the raw and adjusted values to three significant figures.}
\label{tab:paired-holm}
\end{table}

\end{document}